\documentclass{article}

\usepackage[main, final]{neurips_2026}

\usepackage[utf8]{inputenc} % allow utf-8 input
\usepackage[T1]{fontenc}    % use 8-bit T1 fonts
\usepackage{hyperref}       % hyperlinks
\usepackage{url}            % simple URL typesetting
\usepackage{booktabs}       % professional-quality tables
\usepackage{amsfonts}       % blackboard math symbols
\usepackage{nicefrac}       % compact symbols for 1/2, etc.
\usepackage{microtype}      % microtypography
\usepackage{xcolor}         % colors
\usepackage{graphicx}
\usepackage{wrapfig}
\usepackage{amsmath}
\usepackage{natbib}
\usepackage{amsfonts}
\usepackage{bbm}
\usepackage[table,xcdraw]{xcolor}
\usepackage{colortbl}
\usepackage{tabularx} 
\usepackage{array}
\usepackage{multirow}
\usepackage{algorithm}
\usepackage{algpseudocode}
\usepackage[dvipsnames]{xcolor}
\usepackage{caption}
\usepackage{wrapfig}
\usepackage{xspace}
\usepackage[most]{tcolorbox}
\usepackage{amssymb}
\usepackage{enumitem}

\usepackage[utf8]{inputenc}
\usepackage[T1]{fontenc}
\usepackage[title]{appendix} % 规范附录格式
\usepackage{etoc} % 核心：控制局部目录
\usepackage{lipsum} % 仅用于生成占位文字

\newcolumntype{Y}{>{\centering\arraybackslash}X}
\newcommand\figref[1]{Figure~\ref{#1}}

\newcommand\tabref[1]{Table~\ref{#1}}

\newcommand\secref[1]{\S\ref{#1}}
\newcommand\equref[1]{Eqn.~(\ref{#1})}
\newcommand\appref[1]{Appendix~\ref{#1}}
\newcommand{\fakeparagraph}[1]
{\vspace{1mm}\noindent\textbf{#1}}

\definecolor{lightbluepurple}{RGB}{235, 240, 250}

\newcommand{\sysname}{$\textsc{Spark}$}
\newcommand{\sysnamefull}{\textbf{S}patiotemporal \textbf{P}ath-\textbf{A}ware \textbf{R}easoning paradigm based on  experiential \textbf{K}nowledge}

\title{\sysname{}: Path-Aware Experiential Self-Evolution for VLMs Spatiotemporal Reasoning}
\author{Chengzhengxu Li\textsuperscript{$1$}, Xiaoming Liu\textsuperscript{$1,\ast$}, Zhaohan Zhang\textsuperscript{$2$}, Yu Lan\textsuperscript{$1$}, \\ \textbf{Zicheng Zhao\textsuperscript{$1$}, Bingxiang Wang\textsuperscript{$1$}, Cong Wang\textsuperscript{$3$}, Chao Shen\textsuperscript{$1$}}\\
  \textsuperscript{1}Faculty of Electronic and Information Engineering, Xi’an Jiaotong University\\
  \textsuperscript{2}Queen Mary University of London, UK  \quad 
  \textsuperscript{3}City University of Hong Kong \\
  \textsuperscript{$\ast$} Corresponding author\\
  \texttt{\{czx.li, zzc0109\}@stu.xjtu.edu.cn}\\
  \texttt{\{xm.liu, ylan2020, chaoshen\}@xjtu.edu.cn}\\
  \texttt{zhaohan.zhang@qmul.ac.uk} \quad \texttt{congwang@cityu.edu.hk} \\
}

\begin{document}

\maketitle

\begin{abstract}
While vision-language models (VLMs) perform well on general tasks, their spatiotemporal reasoning remains limited. 
Existing distillation and Reinforcement Learning (RL) methods are often computationally expensive and poorly generalizable.
Recent studies suggest that model self-improvement by experience distilled from success and failure trajectories is a promising direction.
However, in VLM tasks where reasoning must be grounded in visual information, valuable signals of reasoning quality arise not only from final outcomes, but also from how faithfully the reasoning path interacts with visual information. 
We examine the dependency between reasoning paths and visual information, and observe that high-quality paths exhibit stronger visual anchoring and greater visual dependency.
Building on this observation, we introduce the \sysnamefull{} (\sysname{}) that encourages the model to explore and exploit valuable experiences derived from paths with subtle quality differences. 
To enable diverse and efficient path exploration, we integrate Monte Carlo Tree Search (MCTS) with fine-grained visual rewards and submodular optimization, allowing the search process to prune redundant branches while preserving critical reasoning paths. 
We further present a training-free experience construction mechanism that converts contrastive pairs of distinct-value paths into structured experiences, which are dynamically injected into the VLM through similarity-based retrieval during inference. Extensive experiments demonstrate that \sysname{} enables Qwen3.5-9B to achieve an average accuracy of 61.17\% across three benchmarks, outperforming Gemini-3-Pro (57.20\%).
The code will be available
at: \url{https://github.com/czx-li/spark}.
\end{abstract}

\section{Introduction}\label{sec:intro}
Humans naturally possess spatiotemporal intelligence, a cognitive capacity that transcends the perception of static 3D geometric forms by integrating time as an inherent dimension of comprehension \cite{akamatsu2023spatiotemporal, maniadakis2011temporal,guo2026x}. 
This ability to reason about the world within a spatiotemporal framework, which unites three-dimensional space with the progression of time, allows us to navigate and act effectively in dynamically changing environments using nothing but visual inputs \cite{chen2025think}.
Such spatiotemporal reasoning ability is crucial for interactive artificial intelligence systems, including robotics \cite{huang2026robostream}, virtual reality \cite{ranasinghe2017ambiotherm}, and embodied agents \cite{xia2018gibson}, as navigating dynamic scenarios requires continuous comprehension of evolving spatial relationships over time. 
While Visual Language Models (VLMs) have demonstrated remarkable general intelligence across various tasks, such as mathematical reasoning \cite{wu2026astar}, code generation \cite{venuto2024code}, and image-text grounding \cite{wang2023enhancing}, their capabilities in spatiotemporal understanding and reasoning remain largely underdeveloped \cite{zhou2025vlm4d,wasi2026timespot}.
%To improve the spatiotemporal capabilities of VLMs, a feasible solution is large-scale expert distillation \cite{fan2025vlm, zheng2025learning, dihan2025mapeval, yang2025mmsi}. 
%Researchers collect massive high-quality spatiotemporal understanding data based on SOTA models or domain experts, then distill and inject the contained expert knowledge into VLMs via fine-tuning. 
%However, such data collection methods are often costly and fails to fully cover real-world spatiotemporal scenarios \cite{wang2025sota}. 
%Additionally, inherent biases in SOTA models or experts may be transferred to VLMs during distillation, affecting the generalization of their spatiotemporal understanding \cite{lee2025quantification}.
%Another promising alternative is RL, in which VLMs acquire knowledge through autonomous exploration to optimize the expected cumulative reward \cite{huang20253d, yin2026mllm}.
%For instance, \cite{wu2025spatial} train models via Group Relative Policy Optimization \cite{liu2024deepseek} (GRPO) to enhance the spatiotemporal understanding capabilities of VLMs.
%However, existing works often tie training rewards solely to reasoning accuracy, with sparse rewards leading to similar reasoning paths and insufficient exploration diversity \cite{zheng2025group,feng2025rewardmap}.
%More importantly, the knowledge acquired by all these methods is parameterized and cannot be transferred across models, resulting them difficult to be widely used.
To enhance the spatiotemporal capabilities of VLMs, existing paradigms predominantly rely on large-scale expert distillation \cite{fan2025vlm, zheng2025learning, dihan2025mapeval, yang2025mmsi} or Reinforcement Learning (RL) \cite{wu2025spatial, yin2026mllm, huang20253d}. 
While effective, these training-based methods are often hindered by high data costs, sparse rewards, and inherent biases in teacher models \cite{lee2025quantification,zheng2025group,feng2025rewardmap}. 
More importantly, the knowledge acquired is implicitly parameterized and non-transferable, resulting in poor scalability and a lack of transparency in reasoning.
More definitions to this task refer to \appref{app:td}.

%\begin{figure*}[tbp]
%    \centering
%    \resizebox{1\textwidth}{!}{%
%        \includegraphics{figure/intro.pdf} 
%    }
%    \caption{Comparison of spatiotemporal enhancement paradigms.\xm{this figure seems to not necessary. if we keep it, it need more explanations, more information}}
%    \label{fig:intro} 
%\end{figure*}

Instead of relying on repetitive parameter training, recent works \cite{zhao2026thinking, zhao2024expel,chen2024learning,wang2025exploring} have explored experience-driven self-evolution paradigm, where models extract reusable lessons from failed paths and use them as references for future actions. 
This experiential paradigm provides a more lightweight, interpretable, and adaptable mechanism for improving model decision-making \cite{allard2026experiential,wu2026astar}. 
We analogize the model’s experience acquisition process to a student learning from a constructed mistake notebook \cite{su2025mistake, zhang2025agent}. 
In this process, the value of the acquired experience is fundamentally determined by the quality of the notebook: only when failure details are finely perceived can they provide useful guidance for future decision-making.
However, existing works on experience extraction is primarily outcome-based, where path quality is judged by the correctness of the final decision \cite{liu2025mmc,wu2026astar,wang2025visuothink}. 
Such evaluation falls short in capturing fine-grained differences in reasoning quality, especially when paths share the same final outcome but differ substantially in their reasoning and decision process \cite{yuan2025visual}.
To distinguish reasoning paths of varying quality beyond accuracy, we probe the question: \textit{What properties do high-quality reasoning paths exhibit for visual input?} 
Through pilot experiments in \secref{sec:pilot}, we obtain the following finding ($\mathcal{F}$): {\color[RGB]{0, 81, 186}{\textbf{The reasoning paths with better performance exhibit stronger visual anchoring and greater visual dependency.}}}

This observation motivates us to propose \sysnamefull (\sysname). Under this paradigm, we encourage VLMs to autonomously and diversely explore spatiotemporal reasoning paths, and to acquire transferable experience from their quality discrepancies. 
Specifically, we first design a visual-based fine reward to encourage VLMs to favor paths with high-quality potential. 
Building on this reward, we adopt MCTS to enable autonomous exploration of spatiotemporal reasoning paths. 
To address the inherent path redundancy and search inefficiency of vanilla MCTS \cite{schramm2024provably, james2017analysis, ha2025dsg}, we introduce submodular optimization for greedy search-space pruning, removing redundant branches while preserving reasoning diversity. 
Finally, we present a training-free experience construction mechanism: inspired by Direct Preference Optimization (DPO) \cite{rafailov2023direct}, we convert contrastive pairs of reasoning paths with distinct quality into structured experience, which is dynamically injected into the VLM through similarity-based retrieval during inference.

Our method features four prominent advantages. 
\textit{i)} \textbf{Performance Advancement (\secref{sec:main_com})}: Extensive experiments on four open-source models (Qwen3.5/3-vl, InternVL3.5, LLaVA-NeXT) and three spatiotemporal benchmarks (VLM4D \cite{zhou2025vlm4d}, DSI \cite{zhang2025dsi}, VSI \cite{yang2025thinking}) show that \sysname{} adaptively captures task-aligned high-quality reasoning patterns, achieving substantial performance gains. For instance, it enables Qwen3.5-9B \cite{team2026qwen3} to reach 61.17\% average accuracy, outperforming the Gemini-3-Pro (57.20\%) \cite{gemini3}. 
\textit{ii)} \textbf{Enhanced Efficiency (\secref{sec:ds})}: As a training-free framework, it matches SOTA baselines with only a small set of prior samples, significantly reducing data annotation and computational costs. 
\textit{iii)} \textbf{High Flexibility (\secref{sec:flex})}: Designed as a plug-and-play test-time module, the \sysname{} seamlessly integrates with post-training techniques like SFT and GRPO \cite{liu2024deepseek} without architectural modifications. 
\textit{iv)} \textbf{Strong Generalization (\secref{sec:gengeral})}: Structured textual experience from spatiotemporal reasoning paths generalizes effectively across different datasets and VLM models.

\section{Related Work}
\fakeparagraph{Spatiotemporal Intelligence in VLMs.} 
Spatiotemporal intelligence focuses on endowing artificial intelligence (AI) with human-like understanding capabilities regarding the physical world, which is widely regarded as a pivotal cornerstone for realizing General Embodied AI \cite{lecun2022path, savva2019habitat}.
Fueled by the strong reasoning capability of Large Language Models (LLMs) \cite{wei2022chain,yang2025emergent,guo2026less,li2026can,zhang2026confidence}, the research field has undergone a paradigm shift toward unified VLMs \cite{Qwen2.5-VL,bai2025qwen3}.
By leveraging cross-modal alignment, modern VLMs move beyond isolated modal modeling to achieve holistic, semantic-aware understanding of complex dynamic scenes \cite{team2026qwen3,wang2025internvl3,li2024llava}.
Therefore, current spatiotemporal intelligence mainly evolves along two lines: large-scale expert distillation and RL \cite{zheng2025learning, huang20253d}.
The former inherits LLM instruction alignment, distilling geometric priors from SOTA domain experts into task-specific modules and learnable parameters of VLMs \cite{dihan2025mapeval, yang2025mmsi}.
For example, Fan et al.\cite{fan2025vlm} incorporates 3D geometric priors distilled from reconstruction experts into its geometry encoder to support precise spatial reasoning in VLMs.
In contrast, RL enables VLMs to develop spatiotemporal intelligence via autonomous exploration, and enhances reasoning by maximizing cumulative rewards \cite{wu2025spatial, yin2026mllm}.
Nevertheless, both paradigms suffer from poor generalization and non-transferable parameterization, constrained by limited teacher knowledge and sparse reward signals.
To tackle these limitations, our work converts autonomous exploration into explicit textual experiences, facilitating efficient capability enhancement and cross-framework knowledge generalization for VLMs.

\fakeparagraph{Experiential Self-Evolution.}
Different from conventional training optimization, experience-driven self-evolution has recently emerged as a promising paradigm to empower models \cite{zhao2026thinking,chen2024learning,wang2025exploring}. 
These methods enable models to evolve autonomously by extracting reusable empirical knowledge from historical reasoning paths, especially erroneous failure paths \cite{zhang2025agent,pengregenesis,zhao2024expel}. 
For instance, Wu et al.\cite{wu2025evolver} distills historical trajectories offline into reusable policy principles, which are then retrieved during online interactions to guide decision-making.
And Zhou et al.\cite{zhou2024self} enhances generalization in complex tasks by autonomously discovering reusable reasoning structures from historical reasoning.
However, most existing experience-driven frameworks rely on outcome-based evaluation, which treats the final success or failure as the sole signal for experience extraction \cite{liu2025mmc,wu2026astar,wang2025visuothink, li2024dialogue}.
Our work shifts this focus from binary outcomes to fine-grained process assessment, ensuring that the distilled experiences capture the nuances of spatiotemporal reasoning and visual information.

\section{Visual Information Drives Spatiotemporal Reasoning}\label{sec:pilot}
%Input-level attribution has been extensively explored in the interpretability research of VLMs \cite{ben2024lvlm, xing2025large, li2025token}. 
%Regarding the dependency of token generation on visual inputs, \cite{chen2025mllms} attribute selected tokens to compact perceptual regions and quantify the relative impact of linguistic priors versus perceptual evidence.

In this section, we examine the correlation between visual input and reasoning path from the perspective of  anchoring and dependency for visual information, aiming to clarify: \textit{What properties do high-quality reasoning paths exhibit for visual input?}
Therefore, we introduce two metrics: Visual Anchoring (VA) and Visual Dependency (VD).
Specifically, VA measures the concentration level of visual information contributions to reasoning path generation.
A higher VA value indicates that the visual contribution is highly peaked at a specific few regions, reflecting a decisive anchoring on specific visual information. 
Conversely, a lower VA score suggests that the reasoning is less anchored in visual cues and may instead be driven by internal linguistic habits.
VD quantifies the extent to which visual information contributes to the generation of a reasoning path.
A higher VD score confirms that the reasoning path is observation-driven, where key logical transitions are triggered by visual cues rather than linguistic inertia.

%Inspired by this, we conduct pilot experiments to investigate a core questions:
%\textit{what properties do high-quality spatiotemporal reasoning paths?}
%Most existing methods rely solely on the accuracy of the VLM's final output as the metric for evaluating the quality of the entire reasoning path. \cite{wang2025visuothink,wu2026astar} 
%This evaluation ignores process-fact alignment, leaving hallucination-induced logical errors undetected. \cite{guan2024hallusionbench}
%In this section, we present a series of pilot experiments using Qwen3.5-9B \cite{team2026qwen3} as the backbone to analyze the correlation between reasoning path quality and its visual grounding. 
%By analyzing reasoning paths of varying quality during the forward pass, we investigate: (i) how the VLM focuses, and (ii) what the VLM relies on when spatial-temporal reasoning paths are generated.

%\fakeparagraph{Background.} 
%Input-level attribution has been extensively explored in the interpretability research of VLMs \cite{ben2024lvlm, xing2025large, li2025token}. 
%Regarding the dependency of token generation on visual inputs, \cite{chen2025mllms} attribute selected tokens to compact perceptual regions and quantify the relative impact of linguistic priors versus perceptual evidence. 
%Inspired by this, we extend this investigation to the video modality to explore its specific influence on the generation of reasoning paths.

\paragraph{Definition 4.1 (Visual Anchoring, VA).}
Given a video frame sequence $V = \{v_{1}, \dots, v_{|V|}\}$, a query $Q$, let $r=\{w_{1}, \dots,w_{|r|}\}$ denote the generated token sequence of a generated reasoning step, we first partition each video frame into sub-regions $v_{i}=\{x_{i}^{1}, \dots, x_{i}^{|v_{i}|}\}$ 
\footnote{In this paper, we using SLICO \cite{achanta2012slic} superpixel segmentation for this operation}.
We then quantify the contribution of each sub-region $x_{i}^{j}$ to the generation of $r$ by integrating its \textit{Sufficiency} and \textit{Necessity}:
\begin{equation}\label{eq:cot_contri}
\small
C_{i}^{j}= \underbrace{\sum_{k=1}^{|r|}P_\text{VLM}(w_{k}\mid x_{i}^{j},w_{<k},Q)}_{\text{Sufficiency}}+\underbrace{\sum_{k=1}^{|r|}\left(1-P_\text{VLM}(w_{k}\mid V\setminus x_{i}^{j},w_{<k},Q)\right)}_{\text{Necessity}},
\end{equation}
where $C_{i}^{j}$ reflects the raw evidentiary weight of region $x_{i}^{j}$. 
To further capture the distributional characteristics of these grounding points, we derive the final VA score by measuring the sparsity of the normalized contribution scores $\bar{C_{i}^{j}}$ across all spatiotemporal regions:
\begin{equation}\label{eq:vai_score}
\small
\text{VA}(r) = 1 - \frac{-\textstyle \sum_{i,j} \bar{C_{i}^{j}} \log(\bar{C_{i}^{j}})}{\log(|V| \cdot |v_{i}|)}, \quad \text{where} \quad \bar{C_{i}^{j}} =\frac{(C_{i}^{j})^{\gamma }}{ {\textstyle \sum_{i,j} (C_{i}^{j})^{\gamma }} }.
\end{equation}
Here, $\gamma$ is a temperature coefficient that adjusts the sensitivity of the distribution.

%\textbf{Property:} $\text{VA}(.) \in [0, 1]$. A higher value indicates that the visual contribution is highly peaked at a few key regions, reflecting a decisive anchoring on specific visual evidence. Conversely, a lower VA score suggests that the reasoning is less anchored in visual cues and may instead be driven by internal linguistic habits.

 \begin{figure*}[htbp]
    \centering
    \resizebox{1\textwidth}{!}{%
        \includegraphics{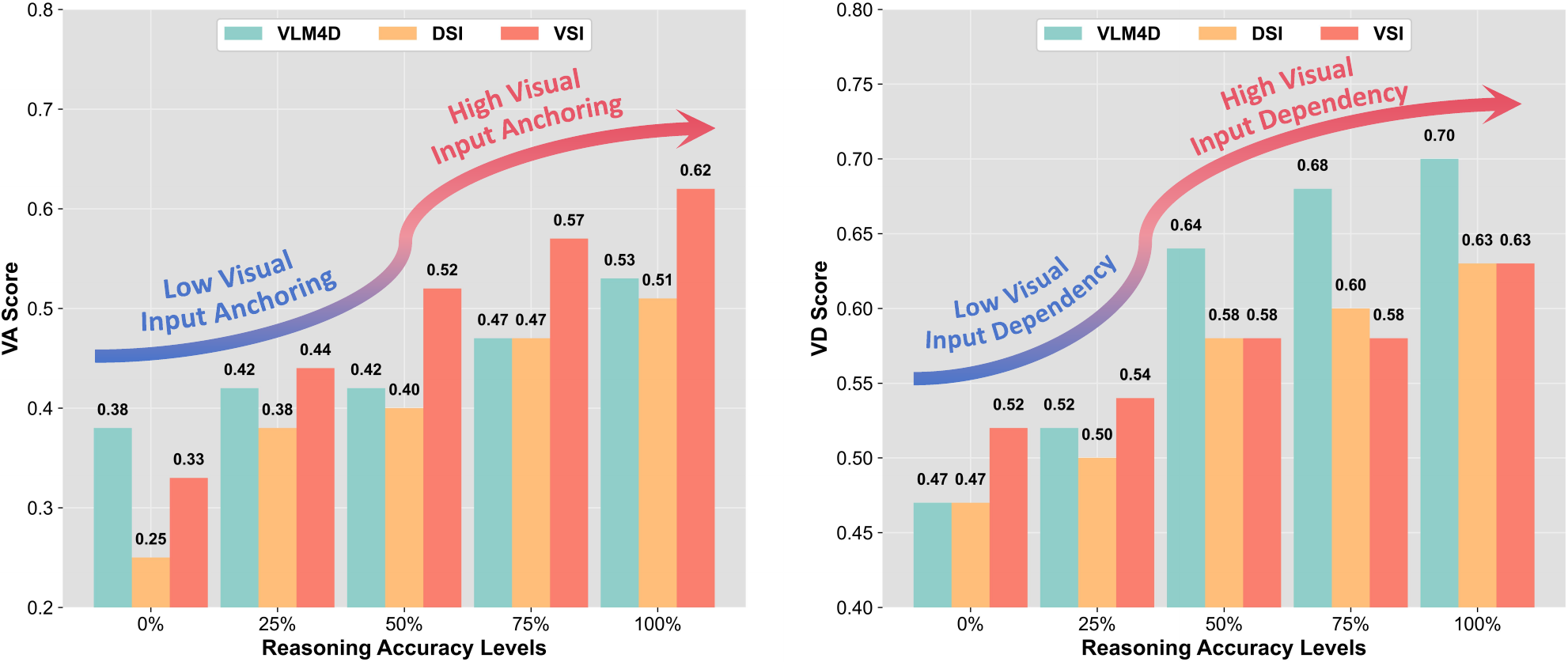} 
    }
    \caption{Reasoning path performance on VA (left) and VD (right) across accuracy levels.}
    \label{fig:metrics_comparison} 
\end{figure*}
%\footnotetext{The datasets involved in experiments include: VLM4D Bench\cite{zhou2025vlm4d}, DSI Bench\cite{zhang2025dsi}, and VSI Bench\cite{yang2025thinking}.}
\paragraph{Definition 4.2 (Visual Dependency, VD).}
For any token $w_k$ in reasoning step $r$, we define the Visual Dependency Index $I_{k}$ to quantify the VLM's reliance on visual input during generation:
\begin{equation}\label{eq:modality_dep}
\small
I_{k} = {\textstyle \sum_{i,j}}\left (  P_\text{VLM}(w_{k}\mid x_{<i}^{<j},w_{<k},Q)-\min_{x_{i}^{j}\in V}P_\text{VLM}(w_{k}\mid x_{i}^{j},w_{<k},Q)\right ).
\end{equation}
A high $I_k$ indicates that the generation of token $w_k$ is highly sensitive to visual variations, signifying strong modality dependency. 
To eliminate biases arising from varying path lengths or filler language, we define the aggregate Visual Dependency (VD) score by averaging the top-$5$ most sensitive tokens:
\begin{equation}\label{eq:vd_topk}
\small
\text{VD}(r) = \frac{1}{K} \sum_{k \in \mathcal{K}} I_{k}, \quad \text{where } \mathcal{K} = \text{Top-}5({I_k}_{k=1}^{|r|}).
\end{equation}
By focusing on these core visual-driven segments, $\text{VD}(r)$ provides a robust measure of reasoning faithfulness that remains invariant to response verbosity.

To explore the correlation between visual input and reasoning path quality, we adopt Qwen3.5-9B \cite{team2026qwen3} for reasoning path collection on three spatio-temporal reasoning datasets: VLM4D Bench\cite{zhou2025vlm4d}, DSI Bench\cite{zhang2025dsi}, and VSI Bench\cite{yang2025thinking}. 
We sample 200 samples from each dataset and leverage the standard MCTS method to explore reasoning paths for every sample. 
For each reasoning path, we employ the average accuracy of its results across four evaluations as the quality assessment metric \footnote{We use the reasoning path as a starting point, inputting it into VLM as the prompt to guide model to continue generating until a final result is obtained, and then assess whether this result aligns with the ground truth. This operation is widely applied in outcome-based methods to assess the quality of reasoning paths \cite{song2025outcome, xu2025llava}.}. 
We then categorize all reasoning paths into five accuracy levels: 0\%, 25\%, 50\%, 75\% and 100\%, and compute the average VA and VD values for reasoning paths within each level.

As illustrated in \figref{fig:metrics_comparison}, reasoning paths of high accuracy appear two distinctive features.
\textit{i)} High-quality reasoning paths tend to focus on specific few pieces of sub-regions. 
For instance, \figref{fig:metrics_comparison} (left) shows that the best-performed reasoning paths gain more than 0.6 of visual anchoring score in VSI bench.
This indicates that a few regions contribute the majority of the information in the generation of high-quality inference paths.
\textit{ii)} High-quality reasoning paths show a pronounced reliance on visual information. 
As shown in \figref{fig:metrics_comparison} (right) the best-performed reasoning paths have the most visual dependent score across all comparisons.
This indicates that the generation of high-quality reasoning paths relies on the contribution of visual information.
To summarize, high-quality reasoning paths are characterized by their selective focus on critical visual information and their strong dependence on visual information in the inference process. 
These observations highlight that effective visual reasoning relies on targeted utilization of key visual information, which inspires us to adjust the objective for experience extraction \secref{sec:stage_1} optimization towards increasing VA and VD score.
\appref{app:cs} presents a case study to visually show VA and VD differences across reasoning paths of varied quality.

\section{Methodology}\label{sec:method}
\begin{figure*}[tbp]
    \centering
    \resizebox{1\textwidth}{!}{%
        \includegraphics{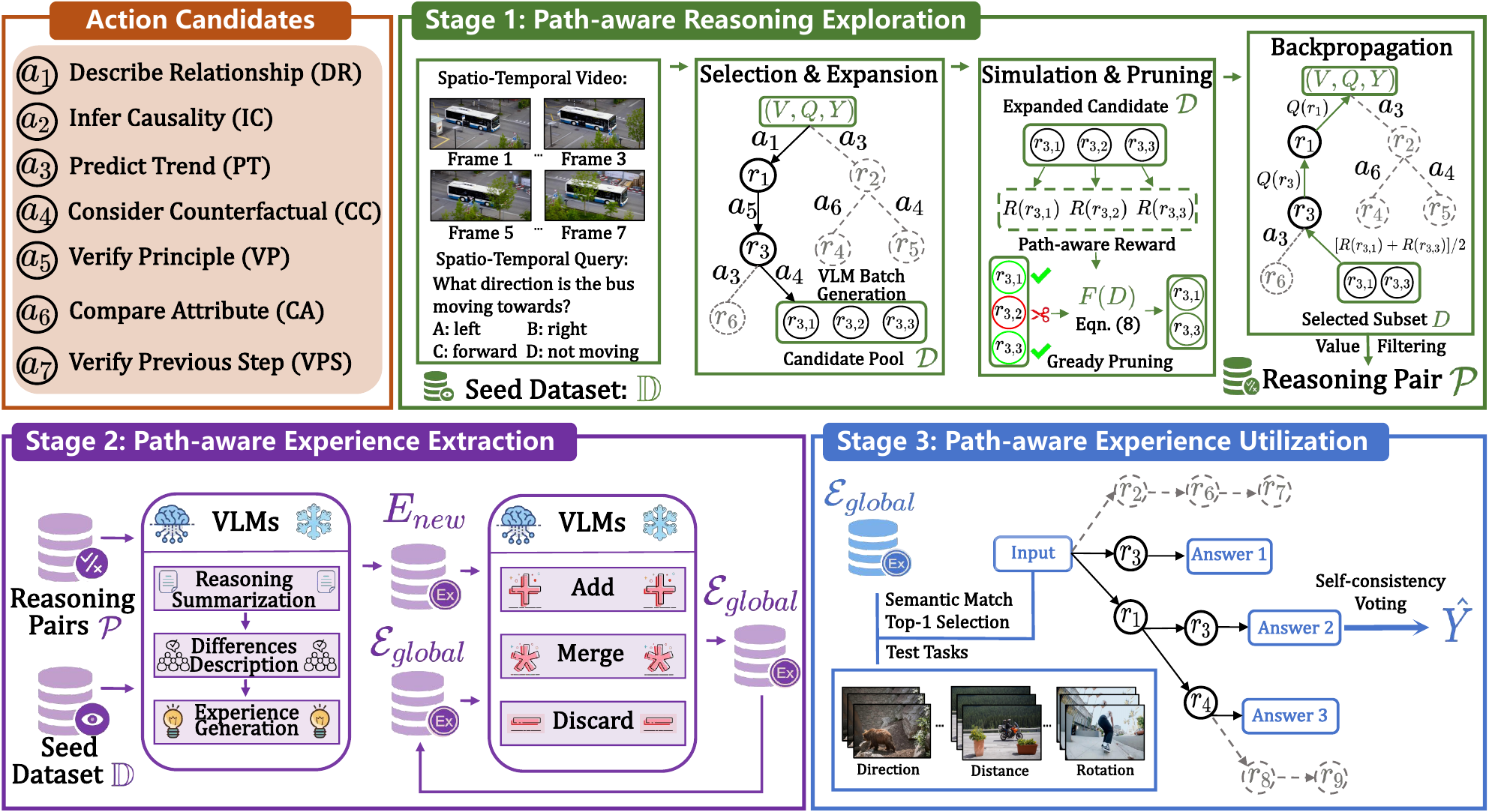} 
    }
    \caption{Overview of \sysname{} Framework. In path-aware reasoning exploration stage \secref{sec:stage_1}, VLMs adopt submodular optimized MCTS with visual reward for efficient exploration. In path-aware experience extraction stage \secref{sec:stage_2}, VLMs generate high-quality spatiotemporal reasoning experience based on the fine-grained differences between reasoning paths. In path-aware experience utilization stage \secref{sec:stage_3}, the adaptive retrieval experience guides VLMs to generate high-quality reasoning paths.}
    \label{fig:main} 
\end{figure*}

Based on the findings presented in \secref{sec:pilot}, we propose \sysname{}, designed to perceive the visual information in reasoning paths to overcome the inherent bottlenecks of traditional outcome-based experience extraction methods.
As illustrated in \figref{fig:main}, our method contains a workflow for experience extraction that leverages an MCTS-based method to explore diverse reasoning paths and constructs structured experiences through pairs of distinct value paths.

\subsection{Path-aware Reasoning Exploration}\label{sec:stage_1}
\fakeparagraph{Formulation and Definition of Reasoning Tree Search.}
We formulate the exploration of each spatiotemporal sample from seed dataset $(V, Q, Y) \in \mathbb{D}$ as a tree search problem, where $Y$ denotes the ground truth. 
The search state $S_t$ is defined as the accumulated reasoning path $(V, Q, r_1, \dots, r_t)$, where $S_0=(V,Q)$ represents the root node.
The subsequent node $r_{t+1}$ denote one reasoning step generated by model $r_{t+1} =\text{VLM}(S_{t};a_{t+1})$, where the subsequent action is sampled from action set $a_{t+1} \sim  \mathcal{A}$.
To effectively guide the VLM in simulating human-like cognitive decomposition, we first define a discrete action set $\mathcal{A}$ that atomizes complex spatiotemporal reasoning into manageable operations. 
Inspired by the reasoning atomization in OpenAI o1 \cite{jaech2024openai} and related cognitive frameworks \cite{yang2024buffer, thawakar2025llamav}, we introduce seven specific spatiotemporal reasoning actions:
\textit{Describe Relationship (DR, a1), Infer Causality (IC, a2), Predict Trend (PT, a3), Consider Counterfactual (CC, a4), Verify Principle (VP, a5), Compare Attributes (CA, a6), and Verify Previous Step (VPS, a7).}
By sampling from this set $\mathcal{A}$, the model can explore the reasoning space in a structured and interpretable manner.

\fakeparagraph{Monte Carlo Tree Search for Reasoning Exploration.}
We employ MCTS to iteratively navigate the reasoning paths. 
This design leverages MCTS to structured search over the reasoning space while prioritizing promising paths \cite{wu2026astar, liu2025mmc}.
The standard exploration follows a four-step cycle within each iteration. 
First, in the \textbf{Selection} phase, we navigate from the root node $S_0$ to a leaf node by applying the Upper Confidence Bounds applied to Trees (UCT) algorithm \cite{kocsis2006bandit}. %$UCT(r) = Q(r) + w \sqrt{\ln N(p) / N(r)}$, where $Q(r)$ is the expected value of node $r$, $p$ is the parent node, $w$ is the exploration weight and $N(\cdot)$ denotes visit counts. 
Second, during \textbf{Expansion}, for a selected leaf node $r_t$, the VLM executes an action $a_t \in \mathcal{A}$ to generate a candidate pool of reasoning steps $\mathcal{C} = \{r_{t+1,1}, \dots, r_{t+1,n}\}$.
%In standard implementations, all $n$ candidates are added to the tree, expanding the search width significantly. 
Third, the \textbf{Simulation} phase evaluates the potential of each new node $r_{t+1, j} \in \mathcal{C}$ by conducting multiple rollouts until a terminal answer $\hat{Y}$ is reached. 
The outcome-based node reward is typically estimated by the average accuracy: $R_{base}(r) = \frac{1}{K} \sum_{k=1}^{K} \mathbbm{1}(\hat{Y}=Y)$, where $K$ is the number of simulations. 
In \textbf{Backpropagation}, the simulated rewards are propagated upward to update the values $Q(r)$ and visit counts $N(r)$ along the selection path.

\fakeparagraph{Path-aware Reward and Submodular Greedy Pruning.}\label{sec:reward_pruning}
While vanilla MCTS supports systematic reasoning path exploration, it suffers notable limitations in spatiotemporal tasks.
Its outcome-based reward fails to capture the fine-grained reasoning quality and unconstrained expansion of the candidate pool \(\mathcal{C}\) brings path redundancy and low search efficiency \cite{schramm2024provably, james2017analysis}.
To bridge these gaps, we propose path-aware reward and submodular greedy Pruning strategy within the \sysname{} framework.
Specifically, guided by our findings in \secref{sec:pilot}, we define a composite reward $R(r_{t,j}) = R_{base}(r_{t,j}) + \alpha \cdot \text{VA}(r_{t,j}) + (1-\alpha) \cdot \text{VD}(r_{t,j})$ for each candidate $r_{t,j} \in \mathcal{C}$, where $\alpha$ is the balance weight, while $\text{VA}$ and $\text{VD}$ quantify the concentration and dependency of reasoning steps on visual input.
This mechanism ensures that the exploration explicitly favors paths that faithfully rely on visual input.
To optimize the search efficiency, we introduce a pruning step after simulation.
We formulate the node selection as a submodular maximization problem: 
\begin{equation}\label{eq:sub}
\small
F(D) = \sum_{r_{t,j} \in \mathcal{C}} \left( R(r_{t,j}) \cdot \max_{r_{t,k} \in D} \text{Sim}(r_{t,j}, r_{t,k}) \right), \quad \text{s.t.} \ |D| = m \le |\mathcal{C}|,
\end{equation}
where $\text{Sim}(\cdot)$ denotes the cosine similarity of VLM's hidden-layer representations. 
We formally prove in \appref{app:sub} that $F(D)$ satisfies the properties of \textbf{monotonicity and submodularity}. Leveraging these properties, we employ the greedy pruning strategy: starting with $D = \emptyset$, we iteratively add the node $r^* = \arg\max_{r \in \mathcal{C} \setminus D} (F(D \cup \{r\}) - F(D))$ that yields the maximum marginal gain until the budget $m$ is reached. 
This method theoretically guarantees a $(1-1/e)$ approximation of the optimal diversity-aware subset \cite{nemhauser1978analysis}, effectively concentrating the search budget on low-redundant reasoning paths.
Upon completing the search, we extract from the tree pairs of sibling nodes $(r_{high}, r_{low})$ whose value scores exceed a specified threshold $\lambda $, i.e., $Q(r_{high}) - Q(r_{low}) > \lambda $. 
These pairs are then aggregated into a dataset $\mathcal{P}$ to provide fine-grained supervision for distilling experiences.
In \appref{app:mcts}, We present the detailed exploration process by pseudocode and illustrations.

\subsection{Path-aware Experience Extraction} \label{sec:stage_2}
Building upon the contrastive path pairs $\mathcal{P}$ collected in \secref{sec:stage_1}, we employ the VLM as a meta-optimizer to transform these raw paths into high-level, transferable spatiotemporal experiences.
Specifically, for each spatiotemporal sample $(V, Q, Y)$, the VLM acts as a cognitive judge by provided prompts to analyze the divergence between the corresponding reasoning paths $(r_{high}, r_{low}) \in \mathcal{P}$, distilling a localized reasoning experience $E_{new}=\text{VLM}(r_{high}, r_{low},V,Q,Y)$. 
To prevent the redundant generation of identical experience, we formulate the construction of the sample-specific experience set $\mathcal{E}_{(V,Q,Y)}$ as a dynamic refinement process. 
Controlled by prompts, the VLM evaluates the semantic relationship between $E_{new}$ and the existing experiences in $\mathcal{E}_{(V,Q,Y)}$ to dynamically execute one of three refinement operations:

\begin{tcolorbox}[
    colback=gray!5, 
    colframe=gray!20, 
    arc=3pt, 
    left=5pt, right=5pt, top=2pt, bottom=2pt
]
\begin{description}[
    leftmargin=2.0em, % 控制第二行文字缩进的位置，使其对齐第一行正文
    labelsep=0.3em,   % 缩短 F1 到文字之间的距离
    nosep,            % 让行与行之间非常紧凑
    font=\normalfont  % 保持标签字体与正文一致
]
    \item \textbf{Add}: Append $E_{new}$ as a novel experience if it shows low overlap with existing experiences.
    \item \textbf{Merge}: Fuse $E_{new}$ with similar experiences to form a more comprehensive reasoning rule.
    \item \textbf{Discard}: Ignore $E_{new}$ if it is identified as semantically redundant with existing experience.
\end{description}
\end{tcolorbox}

Once the sample-specific experience sets $\mathcal{E}_{(V,Q,Y)}$ are constructed for all samples, they are integrated into a unified global experience set, formulated as $\mathcal{E}_{global} = \bigcup_{(V,Q,Y)} \mathcal{E}_{(V,Q,Y)}$, which serves as a high-quality prior knowledge set to guide the model in generating high-quality reasoning paths during subsequent spatiotemporal reasoning tasks.
\appref{app:id} presents the specific prompts.

\subsection{Path-aware Experience Utilization}\label{sec:stage_3}
In the inference phase, \sysname{} adaptively leverages the global experience bank $\mathcal{E}_{global}$ to facilitate the reasoning of test samples. 
Given a new input $(V, Q)$, we first perform a semantic similarity search within $\mathcal{E}_{global}$ to retrieve the most relevant sample-specific set $\mathcal{E}_{(V^*, Q^*)}$: 
\begin{equation}\label{eq:retrieve}
\small
(V^*, Q^*,Y^*) = \arg\max_{(V', Q')} \text{Sim}\left((V, Q), (V', Q')\right), \quad \text{s.t.} \ \mathcal{E}_{(V', Q',Y')} \in \mathcal{E}_{global}.
\end{equation}
Subsequently, we independently prompt the VLM with each individual experience $E_{i} \in \mathcal{E}_{(V^*, Q^*,Y^*)}$ as a task-specific prompt. Finally, we employ a majority voting mechanism to aggregate the multiple generated reasoning outcomes:
\begin{equation}\label{eq:vote}
\small
\hat{Y} = \arg\max_{Y \in \mathcal{Y}} \textstyle\sum_{E_i \in \mathcal{E}_{(V^*, Q^*)}} \mathbbm{1} \left( \text{VLM}(V, Q, E_i) = Y \right),
\end{equation}
where $\mathbbm{1}(\cdot)$ is the indicator function. 
This aggregation process effectively mitigates the bias of individual reasoning paths, synthesizing the collective wisdom of retrieved experiences into a high-fidelity final answer.
\section{Experiments}\label{sec:exper}
\vspace{-0.5em}
To evaluate the effectiveness of \sysname{}, we conduct extensive experiments using Qwen3-VL-8B \cite{bai2025qwen3}, Qwen3.5-9B \cite{team2026qwen3}, InternVL3.5-8B \cite{wang2025internvl3}, and LLaVA-NeXT-7B \cite{li2024llava} as backbones across three spatiotemporal reasoning benchmarks: VLM4D \cite{zhou2025vlm4d}, DSI \cite{zhang2025dsi}, and VSI \cite{yang2025thinking}. 
We benchmark \sysname{} against 18 baseline models across three categories.
Detailed information regarding the datasets, baselines and implementation specifics is provided in the \appref{app:ed}.
%We benchmark SPARK against three categories of baselines:
%\textit{(i) Proprietary Models}: including state-of-the-art models such as GPT-4o \cite{hurst2024gpt}, GPT-5 \cite{singh2025openai}, Gemini-2.5-Pro \cite{comanici2025gemini} and Gemini-3-Pro \cite{gemini3}.
%\textit{(ii) Proprietary Models}: Ranging from the Qwen series \cite{bai2023qwen} to InternVL series \cite{chen2024internvl} and LLaVA series \cite{li2024llava}.
%\textit{(iii) 3D Spatial Reasoning Models}: specifically designed for spatial understanding, such as VLM-3R \cite{fan2025vlm}, VG-LLM \cite{zheng2025learning} and Spatial-MLLM \cite{wu2025spatial}.
We also analyze the superiority of \sysname{} from various aspects: \secref{sec:as} Ablation Study, \secref{sec:flex} Flexibility, \secref{sec:gengeral} Cross-model Generalization, \secref{sec:ds} Data Scaling, \secref{app:cdg} Cross-Domain Generalization, \secref{app:its} Inference Time Scaling, \secref{app:sm} Comparison with Other Search Based Methods, \secref{app:cost} Computational Cost,\secref{app:sa} Statistical Saliency.
%a) Ablation experiments to analyze the effect of modules in DP2O on downstream tasks; b) Universality in few-shot settings; c) Robustness to choice of verbalizers; d) Generalization for PLMs with different sizes; e) Lightweight and Efficiency method deployment.

\vspace{-0.5em}
\subsection{Performance Comparison}\label{sec:main_com}
\begin{table*}[!t]
\centering
\setlength\tabcolsep{3pt}
\resizebox{\textwidth}{!}
{
\begin{tabular}{l | ccc | cccc | ccc|c}
\toprule
\multirow{2}{*}{\textbf{Models}}
& \multicolumn{3}{c|}{\textbf{VLM4D}}
& \multicolumn{4}{c|}{\textbf{DSI}}
& \multicolumn{3}{c|}{\textbf{VSI}} & \multicolumn{1}{c}{\textbf{Avg.}}  \\

& Real & Syn. & ALL
& Obj-Sc. & Obs-Sc. & Obs-Obj & ALL
& Num. & MC & ALL & -\\

\midrule
\rowcolor[RGB]{235,245,252}
\multicolumn{12}{c}{\hspace{3.4cm}\textit{Proprietary Models}} \\

GPT-4o~\cite{hurst2024gpt} & 60.03 & 49.92 & 57.55 & 40.32 & 31.39 & 46.98 & 37.23 & 31.57 & 36.13 & 33.79& 42.86 \\
GPT-5~\cite{singh2025openai} & 64.48 & 63.21 & 64.17 & 38.06 & 35.95 & 60.99 & 40.02 & 49.65 & 44.93 & 47.36& 50.52 \\
Gemini2.5-Pro~\cite{comanici2025gemini} & 63.57 & 57.83 & 62.16 & 44.95 & 44.67 & 61.44 & 46.90 & 48.26 & 47.28 & 47.78 & 52.28\\
Gemini-3-Pro~\cite{gemini3} & 65.65 & 67.99 & 66.22 & 47.35 & 46.42 & 63.09 & 48.92 & 60.28 & 52.39 & 56.45 & 57.20\\

\midrule
\rowcolor[RGB]{235,245,252}
\multicolumn{12}{c}{\hspace{3.4cm}\textit{Open-Source Models}} \\

Qwen2.5-VL-7B~\cite{Qwen2.5-VL} & 43.32 & 45.64 & 43.89 & 34.33 & 29.68 & 48.14 & 34.02 & 30.13 & 32.69 & 31.37 & 36.43\\
Qwen2.5-VL-32B~\cite{Qwen2.5-VL} & 47.13 & 51.03 & 48.09 & 37.45 & 32.70 & 48.32 & 36.77 & 31.47 & 34.65 & 33.02& 39.29 \\
Qwen3-VL-8B~\cite{bai2025qwen3} & 57.55 & 63.37 & 58.98 & 39.47 & 39.95 & 53.68 & 41.47 & 46.92 & 42.86 & 42.15& 47.53 \\
Qwen3-VL-32B~\cite{bai2025qwen3} & 58.30 & 65.28 & 60.01 & 41.68 & 41.28 & 56.73 & 43.40 & 50.43 & 48.53 & 49.51& 50.97 \\
Qwen3.5-9B~\cite{team2026qwen3} & 65.28 & 67.87 & 65.91 & 43.76 & 41.03 & 57.62 & 44.30 & 56.37 & 53.28 & 54.87& 55.03 \\
Qwen3.5-27B~\cite{team2026qwen3} & 65.73 & 68.93 & 66.51 & 43.68 & 42.32 & 58.83 & 44.99 & 59.32 & 58.70 & 59.02& 56.84 \\
InternVideo2.5-8B~\cite{wang2025internvideo2} & 52.56 & 44.58 & 50.60 & 38.73 & 41.61 & 55.84 & 42.15 & 38.22 & 41.25 & 39.69& 44.15 \\
InternVL3.5-8B~\cite{wang2025internvl3} & 42.74 & 40.67 & 42.23 & 38.40 & 30.71 & 49.56 & 36.42 & 32.72 & 37.52 & 35.05 & 37.90\\
InternVL3.5-38B~\cite{wang2025internvl3} & 43.68 & 42.75 & 43.45 & 38.69 & 34.66 & 56.06 & 39.11 & 38.73 & 42.66 & 40.64& 41.07 \\
LLaVA-NeXT-7B~\cite{li2024llava} & 38.25 & 29.97 & 36.22 & 34.68 & 29.49 & 42.00 & 33.32 & 30.78 & 29.34 & 30.08& 33.21 \\
LLaVA-One-Vision-7B~\cite{an2025llava} & 36.04 & 37.58 & 36.42 & 32.35 & 27.43 & 43.47 & 31.59 & 29.52 & 32.19 & 30.82 & 32.94\\

\midrule
\rowcolor[RGB]{235,245,252}
\multicolumn{12}{c}{\hspace{3.3cm}\textit{3D Spatial Reasoning Models}} \\

VLM-3R~\cite{fan2025vlm} & 36.97 & 24.73 & 33.97 & 33.57 & 40.87 & 49.13 & 38.74 & 60.03 & 59.40 & 59.72& 44.14 \\
VG-LLM~\cite{zheng2025learning} & 49.55 & 37.39 & 46.57 & 37.70 & 32.13 & 54.41 & 37.35 & 52.36 & 42.08 & 47.36& 43.76 \\
Spatial-MLLM~\cite{wu2025spatial} & 39.85 & 33.92 & 38.40 & 33.59 & 28.84 & 52.33 & 41.99 & 52.48 & 42.07 & 47.42 & 42.60\\

\midrule
\rowcolor[RGB]{235,245,252}
\multicolumn{12}{c}{\hspace{3.4cm}\textit{Our Models}} \\

\textbf{\sysname{} (Qwen3.5-9B)} & \textbf{71.33} & \textbf{71.46} & \textbf{71.36} & \textbf{50.54} & \textbf{48.81} & \textbf{64.13} & \textbf{51.49} & \textbf{60.54} & \textbf{60.77} & \textbf{60.65}& \textbf{61.17} \\

\sysname{} (Qwen3-VL-8B) & 62.65 & 67.87 & 63.93 & 44.03 & 42.13 & 58.72 & 45.04 & 53.15 & 54.73 & 53.91& 54.29 \\

\sysname{} (InternVL3.5-8B) & 47.39 & 46.27 & 47.12 & 40.82 & 42.53 & 57.24 & 43.64 & 37.19 & 41.63 & 39.35& 43.37 \\

\sysname{} (LLaVA-NeXT-7B) & 42.50 & 34.83 & 40.62 & 38.41 & 33.44 & 46.25 & 37.21 & 35.87 & 34.00 & 34.96 & 37.60\\

\bottomrule
\end{tabular}
}
\caption{Comparison of the accuracy across VLM4D Bench, DSI Bench, and VSI Bench. Bold font indicates the best performance \protect\footnotemark.}
\label{tab:multi_bench}
%\vspace{-1em}
\end{table*}
\footnotetext{The ALL means overall accuracy. For VLM4D, we show 2 categories: Real and Syn. (synthetic). For DSI, we present 3 categories: Obj-Sc. (Object-Scene), Obs-Sc. (Obs-Sc.), Obs-Obj (Observer-Object). For VSI, we present 2 categories: Num. (Numerical Answer) and MC (Multiple-Choice Answer).}

\vspace{-0.5em}
We report the experimental results in \tabref{tab:multi_bench}. 
We find that \sysname{} advances the state-of-the-art in spatio-temporal  reasoning task, with its Qwen3.5-9B variant achieving a leading average accuracy of 61.17\%. 
This performance not only dominates the open-source field but also exceeds proprietary models such as GPT-5 (50.52\%) and Gemini-3-Pro (57.20\%), particularly on VLM4D where it hits a peak of 71.36\%.  
These gains are remarkably consistent across various backbones, yielding improvements of 6.14\% and 6.76\% for the Qwen3.5 and Qwen3-vl series and maintaining steady growth even on base models like LLaVA-NeXT and InternVL3.5. 
Beyond general accuracy, \sysname{} demonstrates superior stability compared to dedicated 3D reasoning models. 
While specialized methods like VLM-3R can reach performance levels comparable to ours on specific benchmarks such as VSI-Bench, their efficacy often fluctuates across more diverse scenarios. 
In contrast, \sysname{} maintains consistent and robust improvements across the entire evaluation suite. 
%This sustained advantage is primarily driven by our experience-based paradigm: instead of relying on static spatial priors, SPARK leverages distilled, historically-validated wisdom to navigate complex tasks. 
By adaptively retrieving high-quality reasoning experiences, our framework effectively bridges the gap between narrow, task-specific perception and generalized, expert-level spatiotemporal understanding.

%==================== Table Ablation ====================
\begin{wraptable}[12]{r}{0.55\textwidth}
    \small
    \centering
    \vspace{-1.4em}
    \begin{tabular}{lcccc}
        \toprule
        \textbf{Model Types} & \textbf{VLM4D} & \textbf{DSI} & \textbf{VSI} & \textbf{Avg.} \\
        \midrule
        \sysname{}           & \textbf{71.36} & \textbf{51.49} & \textbf{60.65} & \textbf{61.17} \\
        - w SC               & 69.20 & 48.73 & 57.38 & 58.44$_{\textcolor{Maroon}{\text{2.73}\downarrow}}$ \\
        - w PT               & 66.82 & 47.31 & 54.53 & 56.22$_{\textcolor{Maroon}{\text{4.95}\downarrow}}$ \\
        - w/o VD             & 69.47 & 48.57 & 58.33 & 57.79$_{\textcolor{Maroon}{\text{3.38}\downarrow}}$ \\
        - w/o VA           & 68.10 & 50.55 & 57.62 & 58.76$_{\textcolor{Maroon}{\text{2.41}\downarrow}}$ \\
        - w/o Pruning        & 66.23 & 45.95 & 57.70 & 56.63$_{\textcolor{Maroon}{\text{4.54}\downarrow}}$ \\
        \bottomrule
    \end{tabular}
    \caption{Ablation Study on \sysname{} (Qwen3.5-9B).We use color \raisebox{0.5ex}{\colorbox{Maroon}{\rule{-1pt}{0pt}}} to indicate the performance changes of different variants relative to the original method.}
    \label{tab:ablation}
\end{wraptable}
\subsection{Ablation Study}\label{sec:as}
%==================== Table Ablation ====================
To comprehensively investigate the contribution of each component within \sysname{} to its final performance, we conduct an extensive ablation study using Qwen3.5-9B as the representative backbone. 
Specifically, we evaluate the following variants:
(1) w/o VD: The VD metric is removed from the reward function in \secref{sec:reward_pruning}.
(2) w/o VA: The VA is excluded from the reward function in \secref{sec:reward_pruning}.
(3) w/o Pruning: The submodular greedy pruning strategy is removed, reverting the exploration process to a standard MCTS algorithm.
(4) w/ PT: The synthesized experiences are replaced with raw reasoning pairs as prompts for the VLM.
(5) w/ SC: The adaptive experience retrieval mechanism is substituted with a standard self‑consistency decoding method.
The results in \tabref{tab:ablation} confirm that \sysname{} achieves the best performance, underscoring the necessity of each integrated module. 
Notably, the performance degradation in the w/o VD (-3.38\%) and w/o VA (-2.41\%) variants demonstrates that pilot-study-guided rewards successfully steer the model toward more visually-grounded and factually accurate reasoning paths. 
Moreover, the significant decline observed in the w/o Pruning variant (-4.54\%) highlights the efficiency of our exploration strategy which proves that submodular pruning is essential for navigating the search space efficiently.

%==================== Figure Flexibility ====================
\begin{wrapfigure}[18]{r}{20em} 
    \begin{center}
    \vspace{-3.5em}
        \includegraphics[width=7cm]{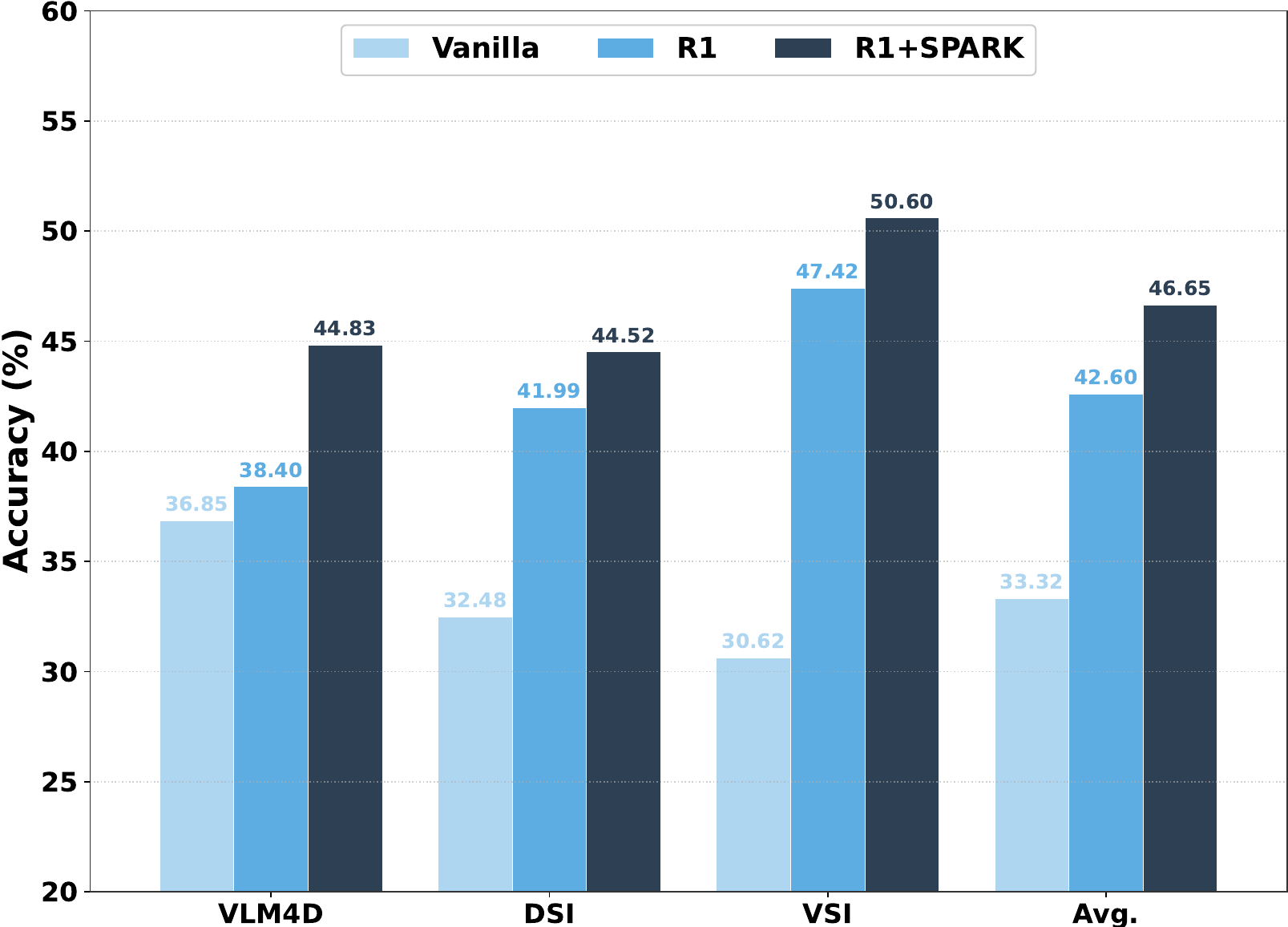}
        \setlength{\abovecaptionskip}{0.2cm} 
        \vspace{-0.2em}
        \caption{Analysis on \sysname{} flexibility. We evaluate three model variants: (i) Vanilla: original Qwen2.5-VL-3B~\cite{Qwen2.5-VL}. (ii) R1: reasoning-enhanced Spatial-MLLM~\cite{wu2025spatial} based on the vanilla model. (iii) R1+SPARK: R1 integrated with \sysname{}.}
        \label{fig:flex}
    \end{center}
\end{wrapfigure}
%==================== Figure Flexibility ====================
\subsection{Analysis on Flexibility}\label{sec:flex}
While \tabref{tab:multi_bench} demonstrates \sysname{}'s flexibility across various VLM backbones, we further investigate its compatibility with models derived from state-of-the-art post-training paradigms.
Specifically, we apply \sysname{} to Spatial-MLLM \cite{wu2025spatial}, an RL-enhanced model trained via Group Relative Policy Optimization (GRPO)~\cite{liu2024deepseek} based on Qwen2.5-VL-3B~\cite{Qwen2.5-VL}.
As illustrated in \figref{fig:flex}, \sysname{} consistently yields performance gains when integrated with this post-trained reasoning model across all benchmarks.
For instance, \sysname{} achieves 42.83\% on VLM4D-Bench, a significant 4.43\% improvement over the strong RL-tuned baseline (38.40\%). 
%The sustained upward trajectory across all metrics indicates that \sysname{} effectively explores reasoning dimensions that remain untapped by standard reinforcement learning. 
These results position \sysname{} as a enhancement that can be seamlessly layered onto advanced reasoning-enhanced VLMs to break through existing performance plateaus.

%==================== Figure Generalization ====================
\begin{figure*}[tbp]
    \centering
    \resizebox{1\textwidth}{!}{%
        \includegraphics{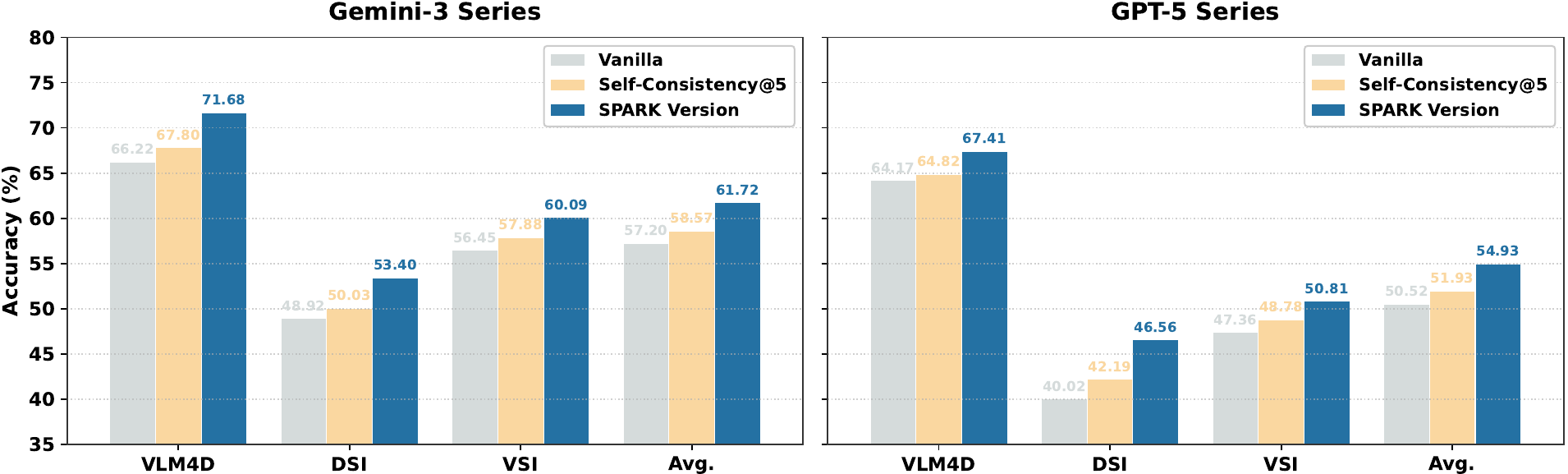} 
    }
    \caption{Analysis on Generalization. Evaluations on Gemini-3-Pro and GPT-5 confirm the high generalization of \sysname{}'s reasoning experiences.}
    \label{fig:geneeral} 
\end{figure*}
%==================== Figure Generalization ====================
\subsection{Analysis on Cross-model Generalization}\label{sec:gengeral}
In this section, we investigate whether the reasoning experiences curated by \sysname{} possess the capacity for cross-model generalization. 
Specifically, we apply the experience set generated by \sysname{} (using Qwen3.5-9B \cite{team2026qwen3} as the source) to significantly larger target backbones: Gemini-3-Pro \cite{gemini3} and GPT-5 \cite{singh2025openai}.
As illustrated in \figref{fig:geneeral}, the experimental results underscore the exceptional transferability of \sysname{}, which consistently yields performance improvements across all evaluated benchmarks. 
Notably, Gemini-3-Pro and GPT-5 achieve average accuracy gains of 4.52\% and 4.41\%, respectively, also outperforming the standard test-time scaling baseline, Self-Consistency@5. 
These findings suggest that \sysname{} effectively distills universal, model-agnostic spatiotemporal reasoning patterns rather than merely overfitting to its source architecture. 
Furthermore, this success validates a promising small-to-large enhancement paradigm: specialized compact models can curate high-quality reasoning insights that effectively catalyze the cognitive performance of frontier large-scale models.

%==================== Figure Data Scaling ====================
\begin{wrapfigure}[15]{r}{20em} 
    \begin{center}
    \vspace{-2em}
        \includegraphics[width=7cm]{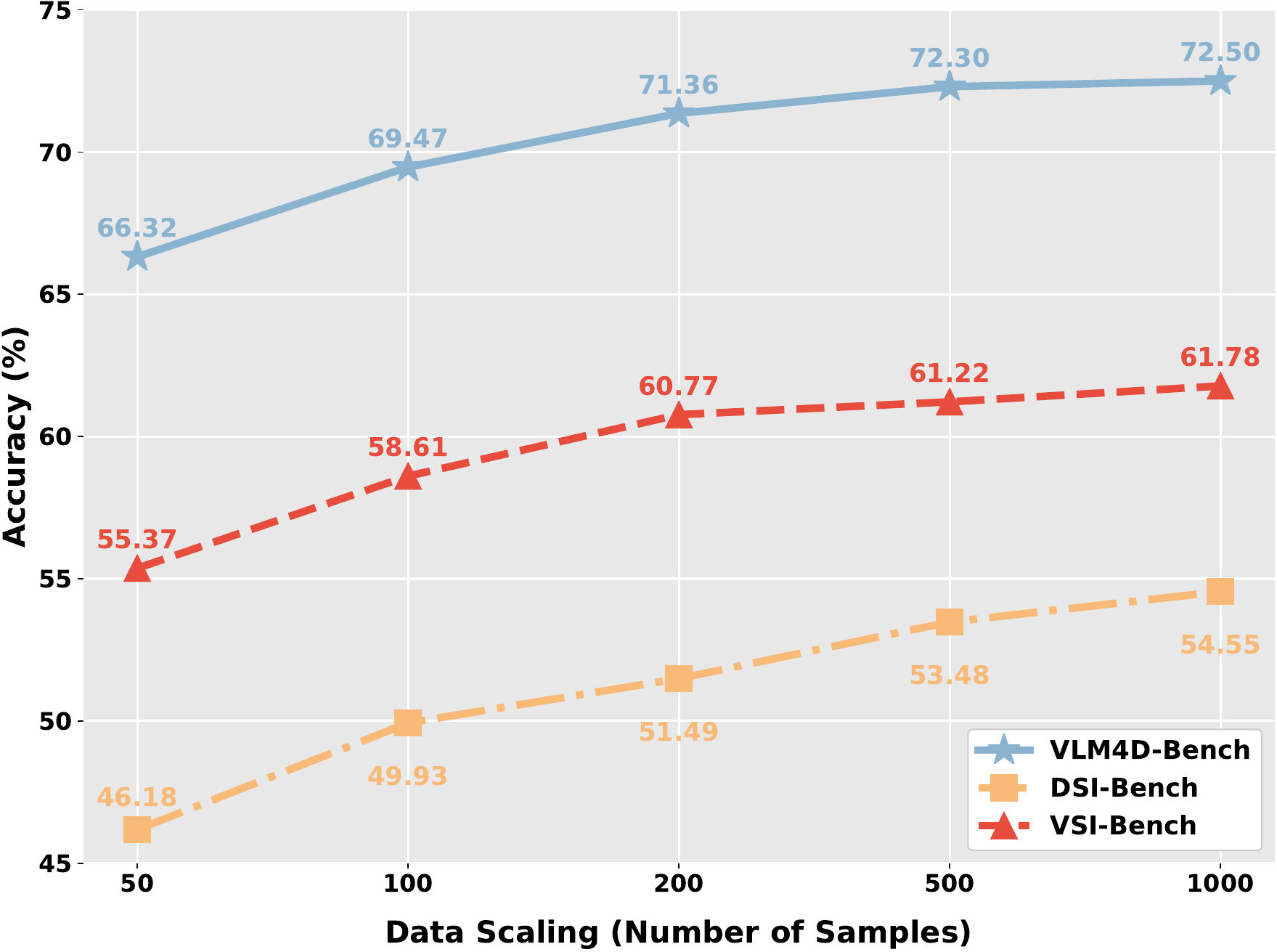}
        \setlength{\abovecaptionskip}{0.2cm}
        \vspace{-1.2em}
        \caption{Analysis on Data Scaling.}
        \label{fig:data_scaling}
    \end{center}
\end{wrapfigure}
%==================== Figure Data Scaling ====================
\subsection{Analysis on Data Scaling}\label{sec:ds}
In this section, we investigate the influence of seed dataset scale on the ultimate performance of \sysname{}. Using Qwen3.5-9B \cite{team2026qwen3} as the representative backbone, we conducted experiments across five distinct seed dataset sizes, with results illustrated in \figref{fig:data_scaling}.
Overall, \sysname{} exhibits strong scalability, as evidenced by a consistent performance upward trend: the average accuracy improves from 66.32\% (with 50 samples) to 72.50\% (with 1,000 samples) in VLM4D benchmark. 
Notably, the high data efficiency of \sysname{} is evident in its ability to deliver substantial performance gains with as few as 200 samples, making it a highly viable solution for resource-limited scenarios. 
Consequently, we adopt a default seed size of 200 samples, a strategic choice that yields an ideal balance between superior reasoning accuracy and the associated computational costs.

\begin{wraptable}[12]{r}{0.6\textwidth}
\vspace{-0.7em}
\begin{tabular}{lcccc}
\toprule
Model & VLM4D & DSI & VSI & Average \\
\midrule
Mulberry\cite{yao2024mulberry} & 0.48 & 0.53 & 0.53 & 0.51 \\
LlamaV-o1\cite{thawakar2025llamav} & 0.48 & 0.42 & 0.46 & 0.45 \\
LLaVA-CoT\cite{xu2025llava} & 0.47 & 0.45 & 0.42 & 0.45 \\
AR-MCTS\cite{dong2025progressive} & 0.52 & \textbf{0.60} & 0.58 & 0.56 \\
Astar\cite{wu2026astar} & 0.48 & 0.53 & 0.56 & 0.52 \\
\sysname{} & \textbf{0.54} & 0.59 & \textbf{0.61} & \textbf{0.58} \\
\bottomrule
\end{tabular}
\caption{Redundancy comparison with search-based methods using Qwen3.5-9B as backbone.}
\label{tab:rrr}
\end{wraptable}

\subsection{Reasoning Paths Redundancy Reduction} 
To mitigate the path redundancy inherent in standard MCTS exploration \cite{schramm2024provably, james2017analysis, ha2025dsg}, we introduced a submodular-based greedy pruning strategy in \secref{sec:method}. 
In this section, we evaluate the effectiveness of \sysname{} in suppressing such redundancy by measuring the semantic overlap between generated reasoning paths.
Specifically, we calculate the average semantic similarity between paths by measuring the cosine similarity of their hidden-layer representations, which are extracted from the Qwen3.5-9B backbone.
We report the final metric as ($1 - \text{Average Semantic Similarity}$), where a higher value signifies lower redundancy and greater exploratory diversity. 
As shown in \tabref{tab:rrr}, \sysname{} consistently achieves the highest scores across most benchmarks, reaching an overall average of $0.58$. 
This outperforms other exploration-based baselines such as Mulberry ($0.51$), LlamaV-o1 ($0.45$), and Astar ($0.52$). These results empirically validate that our submodular pruning strategy effectively filters out semantically repetitive branches, ensuring that the exploration budget is concentrated on distinct and informative reasoning paths.

\subsection{Case Study} \label{sec:cs}
In this section, we present a case study using Qwen3.5-9B across the VLM4D, DSI, and VSI datasets to analyze the reasoning behavior.
As illustrated in \figref{fig:case_1} to \figref{fig:case_6}, we compare the reasoning paths of the same input across different accuracy levels.
Specifically, the heatmaps overlaid on the visual frames represent the attribution $C_{i}^{j}$ in \equref{eq:cot_contri}, denoting the contribution of different sub-regions to the reasoning path. 
The background color of the reasoning tokens below corresponds to the VD metric in \equref{eq:vd_topk} for each token.
Experimental results demonstrate that, for high-quality paths, the sub-regions exhibiting higher contributions $C_{i}^{j}$ are precisely concentrated on task-relevant objects within the visual input, thereby implying higher VA scores.
Meanwhile, more tokens in high-quality paths show a high VD score on visual input.
Conversely, low-quality reasoning paths exhibit dispersed contributions from sub-regions and a reliance on linguistic habits.

\vspace{-0.5em}
\section{Conclusion}
In this work, we explore the potential of experiential self-evolution to enhance the spatiotemporal reasoning of Vision-Language Models (VLMs). We observe that high-quality reasoning paths exhibit distinct characteristics of stronger visual anchoring (VA) and greater visual dependency (VD) compared to lower-quality trajectories. Inspired by this discovery, we propose a \sysnamefull{}, namely \sysname{}.
This method integrates MCTS with fine-grained visual rewards and submodular greedy pruning to enable the autonomous and efficient exploration of diverse reasoning paths. 
To facilitate model evolution, we design a training-free mechanism that distills contrastive path pairs into structured, transferable experiences, which are then adaptively retrieved to guide the VLM during inference. 
Extensive experiments demonstrate that SPARK consistently outperforms existing baselines across multiple benchmarks.
Further analysis verifies that the distilled experiences yield strong cross-model generalization, providing an effective paradigm for spatiotemporal intelligence enhancement.
\vspace{-0.5em}
\section{Limitations}\label{sec:lim}
Despite the effectiveness of SPARK, this study has several limitations.
First, our pilot experiments only covered a limited variety of dataset and vlms. 
In future studies, we plan to extend to more diverse of datasets and vlms.
Second, compared to standard MCTS, the integration of visual reward modeling introduces additional computational cost during the exploration phase. We will explore more efficient variants to mitigate this overhead in future work.
Finally, due to limitations in computational resources, we have not yet conducted experiments on larger models (e.g., 70B+ parameters). 
In the future, should conditions permit, we will further explore the application of \sysname{} in larger-scale models.

\section{Acknowledgements}
This work is supported by National Key R\&D Program (2023YFB3107400), National Natural Science Foundation of China (62272371, 62103323, 62521002, U24B20185, U2441240, 62132011), Initiative Postdocs Supporting Program (BX20190275, BX20200270), China Postdoctoral Science Foundation (2019M663723, 2021M692565), Natural Science Foundation of Shaanxi(2026JC-YXQN-197) and Fundamental Research Funds for the Central Universities under grant (xzy012024144, xzy012025043). Cong Wang was supported in part by the Research Grants Council of HK SAR under Grants CityU 11219025, 11219524, R1012-21, RFS2122-1S04, C6015-23G, and CRS-HKUST601/24. This work was also supported in part by the InnoHK initiative of the Government of the HKSAR and the Laboratory for AI-Powered Financial Technologies (AIFT), and the Guangdong and Hong Kong Universities "1+1+1" Joint Research Collaboration Scheme. Thanks to the New Cornerstone Science Foundation, the Xplorer Prize and K. C. Wong Education Foundation.

%%%%%%%%%%%%%%%%%%%%%%%%%%%%%%%%%%%%%%%%%%%%%%%%%%%%%%%%%%%%
\clearpage
\newpage
\bibliographystyle{unsrt}
\bibliography{neurips_2026}

@article{lecun2022path,
  title={A path towards autonomous machine intelligence version 0.9. 2, 2022-06-27},
  author={LeCun, Yann and others},
  journal={Open Review},
  volume={62},
  number={1},
  pages={1--62},
  year={2022}
}

@inproceedings{li2024dialogue,
  title={Dialogue for prompting: A policy-gradient-based discrete prompt generation for few-shot learning},
  author={Li, Chengzhengxu and Liu, Xiaoming and Wang, Yichen and Li, Duyi and Lan, Yu and Shen, Chao},
  booktitle={Proceedings of the AAAI Conference on Artificial Intelligence},
  volume={38},
  number={16},
  pages={18481--18489},
  year={2024}
}

@article{zhang2026confidence,
  title={When Confidence Rises Too Early: Detecting Shortcut Reasoning via Premature Answer Commitment},
  author={Zhang, Zhaohan and Liu, Junjie and Li, Chengzhengxu and Shen, Chen and Liu, Xiaoming and Shen, Chao and Ye, Jieping and Liu, Ziquan and Patras, Ioannis},
  journal={arXiv preprint arXiv:2609.35074},
  year={2026}
}

@inproceedings{li2026can,
  title={Can Reasoning Path still be Effective as Input? Bridging Post-Reasoning to Chain-of-Thought Compression},
  author={Li, Chengzhengxu and Liu, Xiaoming and Zhang, Zhaohan and Liu, Shengchao and Ma, Guoxin and Lan, Yu and Wang, Cong and Shen, Chao},
  booktitle={Proceedings of the 64th Annual Meeting of the Association for Computational Linguistics (Volume 1: Long Papers)},
  pages={39014--39034},
  year={2026}
}

@article{guo2026x,
  title={$ x^{2} $-Fusion: Cross-Modality and Cross-Dimension Flow Estimation in Event Edge Space},
  author={Guo, Ruishan and Ruan, Ciyu and Wang, Haoyang and Gong, Zihang and Xu, Jingao and Chen, Xinlei},
  journal={arXiv preprint arXiv:2603.16671},
  year={2026}
}

@article{guo2026less,
  title={When less is more: The llm scaling paradox in context compression},
  author={Guo, Ruishan and Liu, Yibing and Ma, Guoxin and Wang, Yan and Zhang, Yueyang and Xia, Long and Chen, Kecheng and Sun, Zhiyuan and Shi, Daiting},
  journal={arXiv preprint arXiv:2602.09789},
  year={2026}
}

@inproceedings{yin2024study,
  title={A study of sentence similarity based on the all-minilm-l6-v2 model with “same semantics, different structure” after fine tuning},
  author={Yin, Chen and Zhang, Zixuan},
  booktitle={2024 2nd International Conference on Image, Algorithms and Artificial Intelligence (ICIAAI 2024)},
  pages={677--684},
  year={2024},
  organization={Atlantis Press}
}

@inproceedings{savva2019habitat,
  title={Habitat: A platform for embodied ai research},
  author={Savva, Manolis and Kadian, Abhishek and Maksymets, Oleksandr and Zhao, Yili and Wijmans, Erik and Jain, Bhavana and Straub, Julian and Liu, Jia and Koltun, Vladlen and Malik, Jitendra and others},
  booktitle={Proceedings of the IEEE/CVF international conference on computer vision},
  pages={9339--9347},
  year={2019}
}

@inproceedings{song2025outcome,
  title={Outcome-based Exploration for LLM Reasoning},
  author={Song, Yuda and Kempe, Julia and Munos, R{\'e}mi},
  booktitle={NeurIPS 2025 Workshop: Second Workshop on Aligning Reinforcement Learning Experimentalists and Theorists}
}

@article{team2026qwen3,
  title={Qwen3. 5-Omni Technical Report},
  author={Team, Qwen},
  journal={arXiv preprint arXiv:2604.15804},
  year={2026}
}

@inproceedings{wang2025visuothink,
  title={Visuothink: Empowering lvlm reasoning with multimodal tree search},
  author={Wang, Yikun and Wang, Siyin and Cheng, Qinyuan and Fei, Zhaoye and Ding, Liang and Guo, Qipeng and Tao, Dacheng and Qiu, Xipeng},
  booktitle={Proceedings of the 63rd Annual Meeting of the Association for Computational Linguistics (Volume 1: Long Papers)},
  pages={21707--21719},
  year={2025}
}

@inproceedings{wu2026astar,
  title={AStar: Boosting Multimodal Reasoning with Automated Structured Thinking},
  author={Wu, Jinyang and Feng, Mingkuan and Zhai, Guocheng and Zhang, Shuai and Lian, Zheng and Lv, Fangrui and Shao, Pengpeng and Jin, Ruihan and Wen, Zhengqi and Tao, Jianhua},
  booktitle={Proceedings of the AAAI Conference on Artificial Intelligence},
  volume={40},
  number={40},
  pages={33926--33934},
  year={2026}
}

@inproceedings{dong2025progressive,
  title={Progressive multimodal reasoning via active retrieval},
  author={Dong, Guanting and Zhang, Chenghao and Deng, Mengjie and Zhu, Yutao and Dou, Zhicheng and Wen, Ji-Rong},
  booktitle={Proceedings of the 63rd Annual Meeting of the Association for Computational Linguistics (Volume 1: Long Papers)},
  pages={3579--3602},
  year={2025}
}

@book{kotz2012breakthroughs,
  title={Breakthroughs in statistics: methodology and distribution},
  author={Kotz, Samuel and Johnson, Norman L},
  year={2012},
  publisher={Springer Science \& Business Media}
}

@inproceedings{kocsis2006bandit,
  title={Bandit based monte-carlo planning},
  author={Kocsis, Levente and Szepesv{\'a}ri, Csaba},
  booktitle={European conference on machine learning},
  pages={282--293},
  year={2006},
  organization={Springer}
}

@inproceedings{xu2025llava,
  title={Llava-cot: Let vision language models reason step-by-step},
  author={Xu, Guowei and Jin, Peng and Wu, Ziang and Li, Hao and Song, Yibing and Sun, Lichao and Yuan, Li},
  booktitle={Proceedings of the IEEE/CVF International Conference on Computer Vision},
  pages={2087--2098},
  year={2025}
}

@article{achanta2012slic,
  title={SLIC superpixels compared to state-of-the-art superpixel methods},
  author={Achanta, Radhakrishna and Shaji, Appu and Smith, Kevin and Lucchi, Aurelien and Fua, Pascal and S{\"u}sstrunk, Sabine},
  journal={IEEE transactions on pattern analysis and machine intelligence},
  volume={34},
  number={11},
  pages={2274--2282},
  year={2012},
  publisher={IEEE}
}

@article{zhang2025dsi,
  title={Dsi-bench: A benchmark for dynamic spatial intelligence},
  author={Zhang, Ziang and Wang, Zehan and Zhang, Guanghao and Dai, Weilong and Xia, Yan and Yan, Ziang and Hong, Minjie and Zhao, Zhou},
  journal={arXiv preprint arXiv:2510.18873},
  year={2025}
}

@inproceedings{zhou2025vlm4d,
  title={Vlm4d: Towards spatiotemporal awareness in vision language models},
  author={Zhou, Shijie and Vilesov, Alexander and He, Xuehai and Wan, Ziyu and Zhang, Shuwang and Nagachandra, Aditya and Chang, Di and Chen, Dongdong and Wang, Xin Eric and Kadambi, Achuta},
  booktitle={Proceedings of the IEEE/CVF international conference on computer vision},
  pages={8600--8612},
  year={2025}
}

@inproceedings{yang2025thinking,
  title={Thinking in space: How multimodal large language models see, remember, and recall spaces},
  author={Yang, Jihan and Yang, Shusheng and Gupta, Anjali W and Han, Rilyn and Fei-Fei, Li and Xie, Saining},
  booktitle={Proceedings of the Computer Vision and Pattern Recognition Conference},
  pages={10632--10643},
  year={2025}
}

@article{jaech2024openai,
  title={Openai o1 system card},
  author={Jaech, Aaron and Kalai, Adam and Lerer, Adam and Richardson, Adam and El-Kishky, Ahmed and Low, Aiden and Helyar, Alec and Madry, Aleksander and Beutel, Alex and Carney, Alex and others},
  journal={arXiv preprint arXiv:2412.16720},
  year={2024}
}

@article{yang2024buffer,
  title={Buffer of thoughts: Thought-augmented reasoning with large language models},
  author={Yang, Ling and Yu, Zhaochen and Zhang, Tianjun and Cao, Shiyi and Xu, Minkai and Zhang, Wentao and Gonzalez, Joseph E and Cui, Bin},
  journal={Advances in Neural Information Processing Systems},
  volume={37},
  pages={113519--113544},
  year={2024}
}

@inproceedings{thawakar2025llamav,
  title={Llamav-o1: Rethinking step-by-step visual reasoning in llms},
  author={Thawakar, Omkar and Dissanayake, Dinura and More, Ketan Pravin and Thawkar, Ritesh and Heakl, Ahmed and Ahsan, Noor and Li, Yuhao and Zumri, Ilmuz Zaman Mohammed and Lahoud, Jean and Anwer, Rao Muhammad and others},
  booktitle={Findings of the Association for Computational Linguistics: ACL 2025},
  pages={24290--24315},
  year={2025}
}

@article{yao2024mulberry,
  title={Mulberry: Empowering mllm with o1-like reasoning and reflection via collective monte carlo tree search},
  author={Yao, Huanjin and Huang, Jiaxing and Wu, Wenhao and Zhang, Jingyi and Wang, Yibo and Liu, Shunyu and Wang, Yingjie and Song, Yuxin and Feng, Haocheng and Shen, Li and others},
  journal={arXiv preprint arXiv:2412.18319},
  year={2024}
}

@article{bai2025qwen3,
  title={Qwen3-vl technical report},
  author={Bai, Shuai and Cai, Yuxuan and Chen, Ruizhe and Chen, Keqin and Chen, Xionghui and Cheng, Zesen and Deng, Lianghao and Ding, Wei and Gao, Chang and Ge, Chunjiang and others},
  journal={arXiv preprint arXiv:2511.21631},
  year={2025}
}

@article{wang2025internvl3,
  title={Internvl3. 5: Advancing open-source multimodal models in versatility, reasoning, and efficiency},
  author={Wang, Weiyun and Gao, Zhangwei and Gu, Lixin and Pu, Hengjun and Cui, Long and Wei, Xingguang and Liu, Zhaoyang and Jing, Linglin and Ye, Shenglong and Shao, Jie and others},
  journal={arXiv preprint arXiv:2508.18265},
  year={2025}
}

@article{li2024llava,
  title={Llava-next-interleave: Tackling multi-image, video, and 3d in large multimodal models},
  author={Li, Feng and Zhang, Renrui and Zhang, Hao and Zhang, Yuanhan and Li, Bo and Li, Wei and Ma, Zejun and Li, Chunyuan},
  journal={arXiv preprint arXiv:2407.07895},
  year={2024}
}

@article{hurst2024gpt,
  title={Gpt-4o system card},
  author={Hurst, Aaron and Lerer, Adam and Goucher, Adam P and Perelman, Adam and Ramesh, Aditya and Clark, Aidan and Ostrow, AJ and Welihinda, Akila and Hayes, Alan and Radford, Alec and others},
  journal={arXiv preprint arXiv:2410.21276},
  year={2024}
}

@article{singh2025openai,
  title={Openai gpt-5 system card},
  author={Singh, Aaditya and Fry, Adam and Perelman, Adam and Tart, Adam and Ganesh, Adi and El-Kishky, Ahmed and McLaughlin, Aidan and Low, Aiden and Ostrow, AJ and Ananthram, Akhila and others},
  journal={arXiv preprint arXiv:2601.03267},
  year={2025}
}

@misc{gemini3,
  title        = {Gemini 3},
  author       = {{Google DeepMind}},
  howpublished = {\url{https://deepmind.google/models/gemini/}},
  year         = {2025},
  note         = {Accessed: 2025-11-01}
}

@article{comanici2025gemini,
  title={Gemini 2.5: Pushing the frontier with advanced reasoning, multimodality, long context, and next generation agentic capabilities},
  author={Comanici, Gheorghe and Bieber, Eric and Schaekermann, Mike and Pasupat, Ice and Sachdeva, Noveen and Dhillon, Inderjit and Blistein, Marcel and Ram, Ori and Zhang, Dan and Rosen, Evan and others},
  journal={arXiv preprint arXiv:2507.06261},
  year={2025}
}

@article{fan2025vlm,
  title={Vlm-3r: Vision-language models augmented with instruction-aligned 3d reconstruction},
  author={Fan, Zhiwen and Zhang, Jian and Li, Renjie and Zhang, Junge and Chen, Runjin and Hu, Hezhen and Wang, Kevin and Qu, Huaizhi and Zhou, Shijie and Wang, Dilin and others},
  journal={arXiv preprint arXiv:2505.20279},
  year={2025}
}

@article{zheng2025learning,
  title={Learning from videos for 3d world: Enhancing mllms with 3d vision geometry priors},
  author={Zheng, Duo and Huang, Shijia and Li, Yanyang and Wang, Liwei},
  journal={arXiv preprint arXiv:2505.24625},
  year={2025}
}

@article{wu2025spatial,
  title={Spatial-mllm: Boosting mllm capabilities in visual-based spatial intelligence},
  author={Wu, Diankun and Liu, Fangfu and Hung, Yi-Hsin and Duan, Yueqi},
  journal={arXiv preprint arXiv:2505.23747},
  year={2025}
}

@article{wang2025internvideo2,
  title={Internvideo2. 5: Empowering video mllms with long and rich context modeling},
  author={Wang, Yi and Li, Xinhao and Yan, Ziang and He, Yinan and Yu, Jiashuo and Zeng, Xiangyu and Wang, Chenting and Ma, Changlian and Huang, Haian and Gao, Jianfei and others},
  journal={arXiv preprint arXiv:2501.12386},
  year={2025}
}

@article{an2025llava,
  title={Llava-onevision-1.5: Fully open framework for democratized multimodal training},
  author={An, Xiang and Xie, Yin and Yang, Kaicheng and Zhang, Wenkang and Zhao, Xiuwei and Cheng, Zheng and Wang, Yirui and Xu, Songcen and Chen, Changrui and Zhu, Didi and others},
  journal={arXiv preprint arXiv:2509.23661},
  year={2025}
}

@article{Qwen2.5-VL,
  title={Qwen2.5-VL Technical Report},
  author={Bai, Shuai and Chen, Keqin and Liu, Xuejing and Wang, Jialin and Ge, Wenbin and Song, Sibo and Dang, Kai and Wang, Peng and Wang, Shijie and Tang, Jun and Zhong, Humen and Zhu, Yuanzhi and Yang, Mingkun and Li, Zhaohai and Wan, Jianqiang and Wang, Pengfei and Ding, Wei and Fu, Zheren and Xu, Yiheng and Ye, Jiabo and Zhang, Xi and Xie, Tianbao and Cheng, Zesen and Zhang, Hang and Yang, Zhibo and Xu, Haiyang and Lin, Junyang},
  journal={arXiv preprint arXiv:2502.13923},
  year={2025}
}

@article{liu2024deepseek,
  title={Deepseek-v3 technical report},
  author={Liu, Aixin and Feng, Bei and Xue, Bing and Wang, Bingxuan and Wu, Bochao and Lu, Chengda and Zhao, Chenggang and Deng, Chengqi and Zhang, Chenyu and Ruan, Chong and others},
  journal={arXiv preprint arXiv:2412.19437},
  year={2024}
}

@article{chen2025think,
  title={Think with 3d: Geometric imagination grounded spatial reasoning from limited views},
  author={Chen, Zhangquan and Zhang, Manyuan and Yu, Xinlei and Luo, Xufang and Sun, Mingze and Pan, Zihao and An, Xiang and Feng, Yan and Pei, Peng and Cai, Xunliang and others},
  journal={arXiv preprint arXiv:2510.18632},
  year={2025}
}

@article{akamatsu2023spatiotemporal,
  title={Spatiotemporal bias of the human gaze toward hierarchical visual features during natural scene viewing},
  author={Akamatsu, Kazuaki and Nishino, Tomohiro and Miyawaki, Yoichi},
  journal={Scientific Reports},
  volume={13},
  number={1},
  pages={8104},
  year={2023},
  publisher={Nature Publishing Group UK London}
}

@article{maniadakis2011temporal,
  title={Temporal cognition: a key ingredient of intelligent systems},
  author={Maniadakis, Michail and Trahanias, Panos},
  journal={Frontiers in neurorobotics},
  volume={5},
  pages={2},
  year={2011},
  publisher={Frontiers Research Foundation}
}

@article{huang2026robostream,
  title={RoboStream: Weaving Spatio-Temporal Reasoning with Memory in Vision-Language Models for Robotics},
  author={Huang, Yuzhi and Wu, Jie and Bu, Weijue and Xiong, Ziyi and Jiang, Gaoyang and Li, Ye and Ji, Kangye and Xie, Shuzhao and Huang, Yue and Wu, Chenglei and others},
  journal={arXiv preprint arXiv:2603.12939},
  year={2026}
}

@article{wasi2026timespot,
  title={TimeSpot: Benchmarking Geo-Temporal Understanding in Vision-Language Models in Real-World Settings},
  author={Wasi, Azmine Toushik and Ridoy, Shahriyar Zaman and Tonmoy, Koushik Ahamed and Tshering, Kinga and Hasan, SM and Faisal, Wahid and Mohiuddin, Tasnim and Parvez, Md Rizwan},
  journal={arXiv preprint arXiv:2603.06687},
  year={2026}
}

@inproceedings{ranasinghe2017ambiotherm,
  title={Ambiotherm: enhancing sense of presence in virtual reality by simulating real-world environmental conditions},
  author={Ranasinghe, Nimesha and Jain, Pravar and Karwita, Shienny and Tolley, David and Do, Ellen Yi-Luen},
  booktitle={Proceedings of the 2017 CHI conference on human factors in computing systems},
  pages={1731--1742},
  year={2017}
}

@inproceedings{xia2018gibson,
  title={Gibson env: Real-world perception for embodied agents},
  author={Xia, Fei and Zamir, Amir R and He, Zhiyang and Sax, Alexander and Malik, Jitendra and Savarese, Silvio},
  booktitle={Proceedings of the IEEE conference on computer vision and pattern recognition},
  pages={9068--9079},
  year={2018}
}

@inproceedings{venuto2024code,
  title={Code as reward: empowering reinforcement learning with VLMs},
  author={Venuto, David and Islam, Sami Nur and Klissarov, Martin and Precup, Doina and Yang, Sherry and Anand, Ankit},
  booktitle={Proceedings of the 41st International Conference on Machine Learning},
  pages={49368--49387},
  year={2024}
}

@article{wang2023enhancing,
  title={Enhancing visual grounding in vision-language pre-training with position-guided text prompts},
  author={Wang, Alex Jinpeng and Zhou, Pan and Shou, Mike Zheng and Yan, Shuicheng},
  journal={IEEE Transactions on Pattern Analysis and Machine Intelligence},
  volume={46},
  number={5},
  pages={3406--3421},
  year={2023},
  publisher={IEEE}
}

@inproceedings{dihan2025mapeval,
  title={MapEval: A Map-Based Evaluation of Geo-Spatial Reasoning in Foundation Models},
  author={Mahir Labib Dihan and MD Tanvir Hassan and MD TANVIR PARVEZ and Md Hasebul Hasan and Md Almash Alam and Muhammad Aamir Cheema and Mohammed Eunus Ali and Md Rizwan Parvez},
  booktitle={International Conference on Machine Learning},
  year={2025},
}

@article{yang2025mmsi,
  title={MMSI-Bench: A Benchmark for Multi-Image Spatial Intelligence},
  author={Yang, Sihan and Xu, Runsen and Xie, Yiman and Yang, Sizhe and Li, Mo and Lin, Jingli and Zhu, Chenming and Chen, Xiaochen and Duan, Haodong and Yue, Xiangyu and others},
  journal={arXiv preprint arXiv:2505.23764},
  year={2025}
}

@inproceedings{lee2025quantification,
  title={Quantification of large language model distillation},
  author={Lee, Sunbowen and Zhou, Junting and Ao, Chang and Li, Kaige and Du, Xeron and He, Sirui and Wu, Haihong and Liu, Tianci and Liu, Jiaheng and Alinejad-Rokny, Hamid and others},
  booktitle={Proceedings of the 63rd Annual Meeting of the Association for Computational Linguistics (Volume 1: Long Papers)},
  pages={4985--5004},
  year={2025}
}

@article{huang20253d,
  title={3d-r1: Enhancing reasoning in 3d vlms for unified scene understanding},
  author={Huang, Ting and Zhang, Zeyu and Tang, Hao},
  journal={arXiv preprint arXiv:2507.23478},
  year={2025}
}

@article{yin2026mllm,
  title={MLLM-4D: Towards Visual-based Spatial-Temporal Intelligence},
  author={Yin, Xingyilang and Li, Chengzhengxu and Chang, Jiahao and Pun, Chi-Man and Cun, Xiaodong},
  journal={arXiv preprint arXiv:2603.00515},
  year={2026}
}

@article{zheng2025group,
  title={Group sequence policy optimization},
  author={Zheng, Chujie and Liu, Shixuan and Li, Mingze and Chen, Xiong-Hui and Yu, Bowen and Gao, Chang and Dang, Kai and Liu, Yuqiong and Men, Rui and Yang, An and others},
  journal={arXiv preprint arXiv:2507.18071},
  year={2025}
}

@article{feng2025rewardmap,
  title={RewardMap: Tackling sparse rewards in fine-grained visual reasoning via multi-stage reinforcement learning},
  author={Feng, Sicheng and Tuo, Kaiwen and Wang, Song and Kong, Lingdong and Zhu, Jianke and Wang, Huan},
  journal={arXiv preprint arXiv:2510.02240},
  year={2025}
}

@inproceedings{schramm2024provably,
  title={Provably Efficient Long-Horizon Exploration in Monte Carlo Tree Search through State Occupancy Regularization},
  author={Schramm, Liam and Boularias, Abdeslam},
  booktitle={International Conference on Machine Learning},
  pages={43828--43861},
  year={2024},
  organization={PMLR}
}

@inproceedings{james2017analysis,
  title={An analysis of monte carlo tree search},
  author={James, Steven and Konidaris, George and Rosman, Benjamin},
  booktitle={Proceedings of the AAAI Conference on Artificial Intelligence},
  volume={31},
  number={1},
  year={2017}
}

@inproceedings{ha2025dsg,
  title={DSG-MCTS: A Dynamic Strategy-Guided Monte Carlo Tree Search for Diversified Reasoning in Large Language Models},
  author={Ha, Rui and Li, Chaozhuo and Pu, Rui and Zhang, Litian and Zhang, Xi and Su, Sen},
  booktitle={Proceedings of the 2025 Conference on Empirical Methods in Natural Language Processing},
  pages={10541--10555},
  year={2025}
}

@article{wei2022chain,
  title={Chain-of-thought prompting elicits reasoning in large language models},
  author={Wei, Jason and Wang, Xuezhi and Schuurmans, Dale and Bosma, Maarten and Xia, Fei and Chi, Ed and Le, Quoc V and Zhou, Denny and others},
  journal={Advances in neural information processing systems},
  volume={35},
  pages={24824--24837},
  year={2022}
}

@article{yang2025emergent,
  title={Emergent symbolic mechanisms support abstract reasoning in large language models},
  author={Yang, Yukang and Campbell, Declan and Huang, Kaixuan and Wang, Mengdi and Cohen, Jonathan and Webb, Taylor},
  journal={arXiv preprint arXiv:2502.20332},
  year={2025}
}

@article{zhao2026thinking,
  title={Thinking with Reasoning Skills: Fewer Tokens, More Accuracy},
  author={Zhao, Guangxiang and Shi, Qilong and Xiao, Xusen and Zhang, Xiangzheng and Yang, Tong and Sun, Lin},
  journal={arXiv preprint arXiv:2604.21764},
  year={2026}
}

@article{zhang2025agent,
  title={Agent learning via early experience},
  author={Zhang, Kai and Chen, Xiangchao and Liu, Bo and Xue, Tianci and Liao, Zeyi and Liu, Zhihan and Wang, Xiyao and Ning, Yuting and Chen, Zhaorun and Fu, Xiaohan and others},
  journal={arXiv preprint arXiv:2510.08558},
  year={2025}
}

@inproceedings{zhao2024expel,
  title={Expel: Llm agents are experiential learners},
  author={Zhao, Andrew and Huang, Daniel and Xu, Quentin and Lin, Matthieu and Liu, Yong-Jin and Huang, Gao},
  booktitle={Proceedings of the AAAI Conference on Artificial Intelligence},
  volume={38},
  number={17},
  pages={19632--19642},
  year={2024}
}

@inproceedings{liu2025mmc,
  title={Mmc: Iterative refinement of vlm reasoning via mcts-based multimodal critique},
  author={Liu, Shuhang and Zhang, Zhenrong and Hu, Pengfei and Ma, Jiefeng and Du, Jun and Wang, Qing and Zhang, Jianshu and Liu, Quan and Gao, Jianqing and Ma, Feng},
  booktitle={Proceedings of the 3rd International Workshop on Large Generative Models Meet Multimodal Applications},
  pages={11--20},
  year={2025}
}

@inproceedings{chen2024learning,
  title={Learning agent-based modeling with llm companions: Experiences of novices and experts using chatgpt \& netlogo chat},
  author={Chen, John and Lu, Xi and Du, Yuzhou and Rejtig, Michael and Bagley, Ruth and Horn, Mike and Wilensky, Uri},
  booktitle={Proceedings of the 2024 CHI conference on human factors in computing systems},
  pages={1--18},
  year={2024}
}

@inproceedings{wang2025exploring,
  title={Exploring the Impact of Explainability in Large Language Model (LLM) Applications on User Experience},
  author={Wang, Yanyun and Fang, Xumei and Xu, Zan and Li, Jianye and Wang, Luping},
  booktitle={Proceedings of the Extended Abstracts of the CHI Conference on Human Factors in Computing Systems},
  pages={1--8},
  year={2025}
}

@article{su2025mistake,
  title={Mistake Notebook Learning: Selective Batch-Wise Context Optimization for In-Context Learning},
  author={Su, Xuanbo and Zhang, Yingfang and Luo, Hao and Liu, Xiaoteng and Huang, Leo},
  journal={arXiv preprint arXiv:2512.11485},
  year={2025}
}

@article{allard2026experiential,
  title={Experiential Reflective Learning for Self-Improving LLM Agents},
  author={Allard, Marc-Antoine and Teinturier, Arnaud and Xing, Victor and Viaud, Gautier},
  journal={arXiv preprint arXiv:2603.24639},
  year={2026}
}

@article{rafailov2023direct,
  title={Direct preference optimization: Your language model is secretly a reward model},
  author={Rafailov, Rafael and Sharma, Archit and Mitchell, Eric and Manning, Christopher D and Ermon, Stefano and Finn, Chelsea},
  journal={Advances in neural information processing systems},
  volume={36},
  pages={53728--53741},
  year={2023}
}

@inproceedings{pengregenesis,
  title={ReGenesis: LLMs can Grow into Reasoning Generalists via Self-Improvement},
  author={PENG, XIANGYU and Xia, Congying and Yang, Xinyi and Xiong, Caiming and Wu, Chien-Sheng and Xing, Chen},
  booktitle={The Thirteenth International Conference on Learning Representations}
}

@article{wu2025evolver,
  title={Evolver: Self-evolving llm agents through an experience-driven lifecycle},
  author={Wu, Rong and Wang, Xiaoman and Mei, Jianbiao and Cai, Pinlong and Fu, Daocheng and Yang, Cheng and Wen, Licheng and Yang, Xuemeng and Shen, Yufan and Wang, Yuxin and others},
  journal={arXiv preprint arXiv:2510.16079},
  year={2025}
}

@article{zhou2024self,
  title={Self-discover: Large language models self-compose reasoning structures},
  author={Zhou, Pei and Pujara, Jay and Ren, Xiang and Chen, Xinyun and Cheng, Heng-Tze and Le, Quoc V and Zhou, Denny and Mishra, Swaroop and Zheng, Huaixiu S and others},
  journal={Advances in Neural Information Processing Systems},
  volume={37},
  pages={126032--126058},
  year={2024}
}

@article{yuan2025visual,
  title={Visual reasoning tracer: Object-level grounded reasoning benchmark},
  author={Yuan, Haobo and Sun, Yueyi and Li, Yanwei and Zhang, Tao and Deng, Xueqing and Ding, Henghui and Qi, Lu and Wang, Anran and Li, Xiangtai and Yang, Ming-Hsuan},
  journal={arXiv preprint arXiv:2512.05091},
  year={2025}
}

@article{nemhauser1978analysis,
  title={An analysis of approximations for maximizing submodular set functions—I},
  author={Nemhauser, George L and Wolsey, Laurence A and Fisher, Marshall L},
  journal={Mathematical programming},
  volume={14},
  number={1},
  pages={265--294},
  year={1978},
  publisher={Springer}
}

%%%%%%%%%%%%%%%%%%%%%%%%%%%%%%%%%%%%%%%%%%%%%%%%%%%%%%%%%%%%
\newpage
\appendix
% 1. 标题

{\huge \bf Appendix of \sysname{}}

\vspace{1em}
% 2. 简介文字
\noindent This comprehensive supplementary material provides in-depth insights into \sysname{}, covering preliminaries, experimental details, and additional results. The appendix is organized as follows:

\vspace{0.5em}

% 3. 手动构建目录区域

\subsection*{\noindent\Large\bfseries Contents}
\vspace{0.5em}
\hrule
\vspace{0.5em}
\begin{itemize}
    \item[\bf \hyperlink{app:preli}{A}] {\bf Preliminaries} \dotfill \pageref{app:preli}
    \begin{itemize}
        \item[\hyperlink{app:td}{A.1}] Task Definition \dotfill \pageref{app:td}
        \item[\hyperlink{app:mcts}{A.3}] Theoretical Analysis of the Pruning Objective \dotfill \pageref{app:sub}
        \item[\hyperlink{app:sub}{A.2}] Detailed Algorithmic Workflow \dotfill \pageref{app:mcts}

    \end{itemize}
    \item[\bf \hyperlink{app:ed}{B}] {\bf Experimental Details} \dotfill \pageref{app:ed}\
    \begin{itemize}
    \item[\hyperlink{app:dataset}{B.1}] Datasets \dotfill \pageref{app:dataset}
    \item[\hyperlink{app:baseline}{B.2}] Baselines \dotfill \pageref{app:baseline}
    \item[\hyperlink{app:id}{B.3}] Implementation Details \dotfill \pageref{app:id}
    \end{itemize}
    \item[\bf \hyperlink{app:ar}{C}] {\bf Additional Results} \dotfill 
    \pageref{app:ar}
    \begin{itemize}
        \item[\hyperlink{app:cdg}{C.1}] Analysis on Cross-Domain Generalization \dotfill \pageref{app:cdg}
        \item[\hyperlink{app:its}{C.2}] Analysis on Inference Time Scaling \dotfill
        \pageref{app:its}
        \item[\hyperlink{app:sm}{C.3}] Comparison with Other Search Based Methods \dotfill
        \pageref{app:sm}
        \item[\hyperlink{app:cost}{C.4}] Analysis on Computational Cost \dotfill
        \pageref{app:cost}
        \item[\hyperlink{app:sa}{C.5}] Analysis on Statistical Saliency \dotfill
        \pageref{app:sa}
        \item[\hyperlink{app:cs}{C.6}] Case Study \dotfill
        \pageref{app:cs}
        
    \end{itemize}

\end{itemize}
\vspace{0.5em}
\hrule
\vspace{2em}

% --- 附录具体章节 ---
\newpage
\section{Preliminaries} \hypertarget{app:preli}{}\label{app:preli}
In this section, we summarize the definitions of spatiotemporal reasoning tasks \secref{app:td}, and present the preliminary Monte Carlo Tree Search (MCTS) mechanism adopted in our method \secref{app:mcts}. 
In addition, we provide the detailed theoretical proof of the monotonicity and submodularity property for our pruning objective function \secref{app:sub}, to further validate the rationality of our proposed experience construction strategy.

\subsection{Task Definition} \hypertarget{app:td}{}\label{app:td}
This section exhibits the definitions of the spatiotemporal reasoning tasks.

\fakeparagraph{Spatiotemporal Reasoning.} 
We formalize the spatiotemporal understanding task as a state-space search problem with a quadruple \((\mathcal{V}, \mathcal{Q}, \mathcal{R}, \mathcal{Y})\), where \(\mathcal{V}\) denotes the video input space, \(\mathcal{Q}\) the natural language query space, \(\mathcal{R}\) the intermediate reasoning step space, and \(\mathcal{Y}\) the final answer space.
Given a video frame sequence $V = \{v_{1}, \dots, v_{|V|}\} \in \mathcal{V}$ and a query $Q \in \mathcal{Q}$, the VLM iteratively generates a reasoning path $R = \{r_1, \dots, r_{|R|}\} \in \mathcal{R}$:
\begin{align}\label{eq:reasoning_stage}
r_{i} = \text{VLM}(r_{< i}; V, Q), \quad 1 \leq i \leq |R|,
\end{align}
where $r_i$ represents an individual reasoning step. Subsequently, the VLM leverages the context $(V, Q, R)$ to output the final prediction $\hat{Y} \in \mathcal{Y}$:
\begin{align}\label{eq:ansering_stage}
\hat{Y} = \text{VLM}(R, V, Q).
\end{align}
The objective of spatiotemporal reasoning is to enable the VLMs to derive the optimal reasoning path \(R^*\), maximizing \(P_\text{VLM}(\cdot)\) for predicting ground truth answers \(Y \in \mathcal{Y}\):
\begin{align}\label{eq:objective}
R^* = \arg\max_{R\in \mathcal{R}} P_\text{VLM}(\hat{Y}=Y\mid V, Q, R).
\end{align}

\subsection{Theoretical Analysis of the Pruning Objective} \hypertarget{app:sub}{}\label{app:sub}
In this section, we provide the theoretical justification for employing a greedy algorithm to optimize our pruning objective. 
Finding the exact optimal subset $D \subseteq \mathcal{D}$ of size $K$ that maximizes the objective function is computationally intractable (NP-Hard).
However, the greedy strategy can provide a strong $(1 - 1/e)$ approximation guarantee if the objective function is both \textit{monotonic increasing} and \textit{submodular} \cite{nemhauser1978analysis}.
Simply, our objective function can be defined as:
\begin{equation}\label{eq:app_obj}
F(D) = \sum_{x \in \mathcal{D}} \left( R(x) \cdot \max_{y \in D} Sim(x, y) \right),
\end{equation}
where $\mathcal{D}$ is the ground set of all candidate paths, $D \subseteq \mathcal{D}$ is the selected subset, $R(x) \ge 0$ denotes the non-negative reward, and $Sim(x, y)$ denotes the similarity metric.

\fakeparagraph{Theorem 1 (Monotonicity).} 
The function $F(D)$ is monotonic increasing. That is, for any subsets $A \subseteq B \subseteq \mathcal{D}$, we have $F(A) \le F(B)$.

\textbf{Proof.}

For any element $x \in \mathcal{D}$, since $A \subseteq B$, the maximum similarity score over set $B$ must be greater than or equal to the maximum similarity score over set $A$:
\begin{equation}\label{eq:app_m_1}
\max_{y \in A} Sim(x, y) \le \max_{y \in B} Sim(x, y).
\end{equation}
Given that the reward function yields non-negative values ($R(x) \ge 0$), multiplying both sides by $R(x)$ preserves the inequality:
\begin{equation}\label{eq:app_m_2}
R(x) \cdot \max_{y \in A} Sim(x, y) \le R(x) \cdot \max_{y \in B} Sim(x, y).
\end{equation}
Summing this inequality over all elements $x \in \mathcal{D}$ yields:
\begin{equation}\label{eq:app_m_1}
\sum_{x \in \mathcal{D}} \left( R(x) \cdot \max_{y \in A} Sim(x, y) \right) \le \sum_{x \in \mathcal{D}} \left( R(x) \cdot \max_{y \in B} Sim(x, y) \right).
\end{equation}
Thus, $F(A) \le F(B)$, which concludes the proof of monotonicity. \hfill $\blacksquare$

\fakeparagraph{Theorem 2 (Submodularity).} 
The function $F(D)$ is submodular. That is, for any subsets $A \subseteq B \subseteq \mathcal{D}$ and any element $e \in \mathcal{D} \setminus B$, the marginal gain satisfies $F(A \cup \{e\}) - F(A) \ge F(B \cup \{e\}) - F(B)$.

\textbf{Proof.}

Let us denote the marginal gain of adding element $e$ to a set $S$ as $\Delta F(e \mid S) = F(S \cup \{e\}) - F(S)$.
By substituting the definition of $F(S)$, the marginal gain can be written as:
\begin{equation}\label{eq:app_s_1}
\Delta F(e \mid S) = \sum_{x \in \mathcal{D}} R(x) \left[ \max_{y \in S \cup \{e\}} Sim(x, y) - \max_{y \in S} Sim(x, y) \right].
\end{equation}
Notice that $\max_{y \in S \cup \{e\}} Sim(x, y) = \max \left( \max_{y \in S} Sim(x, y), Sim(x, e) \right)$.
To simplify the notation, let $M_x(S) = \max_{y \in S} Sim(x, y)$ represent the maximum similarity between $x$ and the current set $S$. The marginal gain for a single element $x$ becomes:
\begin{equation}\label{eq:app_s_2}
g_x(S) = \max(M_x(S), Sim(x, e)) - M_x(S) = \max(0, Sim(x, e) - M_x(S)).
\end{equation}
Now, we compare $g_x(A)$ and $g_x(B)$ for $A \subseteq B$. Because $A$ is a subset of $B$, we have:
\begin{equation}\label{eq:app_s_3}
M_x(A) \le M_x(B).
\end{equation}
Consider the function $h(z) = \max(0, c - z)$, where $c = Sim(x, e)$ is a constant for a fixed $x$ and $e$. This function $h(z)$ is monotonically non-increasing with respect to $z$. Since $M_x(A) \le M_x(B)$, it logically follows that:
\begin{equation}\label{eq:app_s_4}
h(M_x(A)) \ge h(M_x(B)).
\end{equation}
Which translates to:
\begin{equation}\label{eq:app_s_5}
\max(0, Sim(x, e) - M_x(A)) \ge \max(0, Sim(x, e) - M_x(B)).
\end{equation}
Since $R(x) \ge 0$, multiplying by $R(x)$ gives:
\begin{equation}\label{eq:app_s_6}
R(x) \cdot g_x(A) \ge R(x) \cdot g_x(B).
\end{equation}
Summing this over all $x \in \mathcal{D}$ yields the final inequality:
\begin{equation}\label{eq:app_s_7}
\sum_{x \in \mathcal{D}} R(x) \cdot g_x(A) \ge \sum_{x \in \mathcal{D}} R(x) \cdot g_x(B).
\end{equation}
Therefore, $\Delta F(e \mid A) \ge \Delta F(e \mid B)$. This proves that $F(D)$ satisfies the property of diminishing marginal returns, establishing its submodularity. \hfill $\blacksquare$

In light of these properties, the greedy algorithm is guaranteed to provide a $(1 - 1/e)$ approximation to the optimal subset, ensuring the theoretical robustness of our pruning strategy. This formal justification confirms that \sysname{} effectively balances information coverage and reasoning utility, even when navigating high-dimensional search spaces.

\subsection{Detailed Algorithmic Workflow} 
\begin{figure*}[tbh]
    \centering
    \resizebox{1\textwidth}{!}{%
        \includegraphics{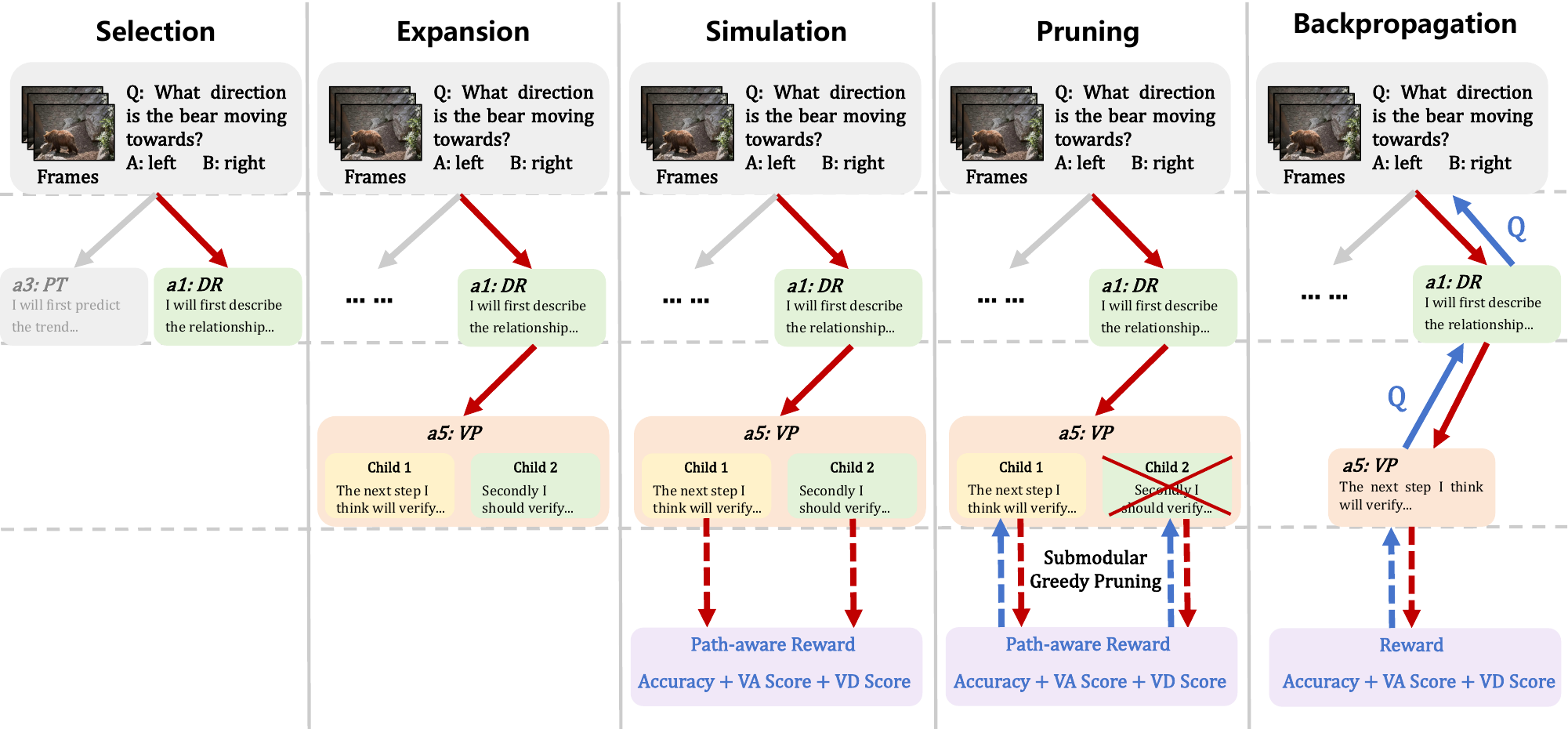} 
    }
    \caption{An illustration of the reasoning exploration stage for \sysname{}.}
    \label{fig:mcts} 
\end{figure*}

\hypertarget{app:mcts}{}\label{app:mcts}
To gain a more comprehensive and intuitive understanding of the \sysname{} framework, this section details its complete path-aware reasoning exploration stage algorithmic workflow.
The main text primarily introduces the core concept of MCTS with our submodular-based greedy pruning algorithm, while Algorithm \ref{algorithm:stage_1} and \figref{fig:mcts} illustrates this process in greater detail.
They illustrate the entire lifecycle of the autonomous reasoning exploration, explicitly highlighting how search nodes are expanded, evaluated, and selectively pruned to maximize pruning objective while strictly bounding the search width.

\section{Experimental Details} \hypertarget{app:ed}{}\label{app:ed}
In this section, we will detail the specifics of the experiments presented in the main text, including the datasets \secref{app:dataset}, comparison methods \secref{app:baseline}, and implementation details of our method \secref{app:id}.

\subsection{Datasets} \hypertarget{app:dataset}{}\label{app:dataset}
To comprehensively evaluate the effectiveness of our method, we conduct experiments on three public spatial-temporal reasoning benchmarks, including VLM4D \cite{zhou2025vlm4d}, DSI \cite{zhang2025dsi}, and VSI \cite{yang2025thinking}. 
These datasets cover mainstream spatialtemporal reasoning tasks including direction and rotation judgment. 
Table \ref{tab:datasets} summarizes the statistics of the datasets used in our main experiments, including the sample sizes of training and test splits.
Notably, none of these benchmarks provide official training partitions. 
Therefore, we randomly sample 200 instances from each dataset with equal proportion to construct a seed training set for empirical learning of our method.
Subsequently, the sampled instances are removed from the test set.

\begin{table}[!h]
\centering
\renewcommand\arraystretch{1}
\tabcolsep=4pt
\begin{tabular}{cccccc} 
\toprule
Datasets& Release & Citation & |Train| &  |Test| & Tasks Type    \\
\midrule
VLM4D& 2025-07&\cite{zhou2025vlm4d}            & 200                   & 1616     & Translation, Rotation, Counting                   \\
DSI & 2025-10  &\cite{zhang2025dsi}              & 200    & 1570  & Translation, Rotation, Distance                                                                      \\
VSI& 2025-11  &\cite{yang2025thinking}               & 200  & 4930                    & Direction, Distance, Counting, Size                                                    \\
\bottomrule
\end{tabular}
\vspace{1em}
\caption{Datasets in the main experiments.}
\label{tab:datasets}
\end{table}

\vspace{-3em}
\subsection{Baselines} \hypertarget{app:baseline}{}\label{app:baseline}
We conducted extensive experiments comparing 18 competitors, including representative models from three categories: Proprietary Models, Open-Source Models, and 3D Spatial Reasoning Models.

\textbf{Proprietary Models:} 
This category represents the current performance of general-purpose VLMs. 
We include the GPT series (GPT-4o \cite{hurst2024gpt} and GPT-5 \cite{singh2025openai}) from OpenAI and the Gemini series (Gemini-2.5-Pro \cite{comanici2025gemini} and Gemini-3-Pro \cite{gemini3}) from Google.
These models are regarded as strong baselines, to evaluate whether our small-scale models with empirical self-evolution capability can match the performance of state-of-the-art industrial models.

\textbf{Open-Source Models:} 
We evaluate a wide range of popular open-source VLMs.
Qwen Series: Including Qwen2.5-VL \cite{Qwen2.5-VL}, Qwen3-VL \cite{bai2025qwen3} and Qwen3.5 \cite{team2026qwen3}, which are known for their strong base reasoning capabilities.
InternVL Series: Specifically InternVideo2.5 \cite{wang2025internvideo2} and InternVL3.5 \cite{wang2025internvl3}, representing models with high-resolution vision encoders and large-scale pre-training.
LLaVA Series: Including LLaVA-NeXT \cite{li2024llava} and LLaVA-One-Vision \cite{an2025llava}, a representative architecture for efficient visual-instruction tuning.

\textbf{3D Spatial Reasoning Models:} 
These models are specifically architected or fine-tuned for spatial and temporal understanding, often through domain-specific expert distillation or reinforcement learning.
VLM-3R \cite{fan2025vlm} and VG-LLM \cite{zheng2025learning}: Models that focus on 3D scene understanding and visual grounding.
Spatial-MLLM \cite{wu2025spatial} underwent instruction fine-tuning and reinforcement learning optimization specifically for understanding spatial relationships.

%===================prompt 1
\begin{table}[h]
\centering
\begin{tcolorbox}[colback=gray!5!white, colframe=gray!50!black,
                  title=Prompt Template for Comparison Models, fonttitle=\bfseries,
                  sharp corners, boxrule=0.5pt]
\small
\texttt{[\{"role": system,} \\
\texttt{"content": You are an **Expert Spatial-Temporal Reasoning Model**. Your task is to generate a **complete, step-by-step Chain-of-Thought (CoT)** to answer the user's question, strictly utilizing the provided video context."} \\

\texttt{"--- OUTPUT FORMAT ---"} \\
\texttt{"Your output **MUST** be the complete reasoning trace followed by the final answer."} \\
\texttt{"1. The reasoning must start with "Let's think step by step."} \\
\texttt{"2. The final answer **MUST** be strictly provided in the XML tag: <answer>The final option letter (A/B/C/D)</answer>"\}}\\

\texttt{\{"role": user}\\
\texttt{"image": \{Video Frames\}}\\
\texttt{"text": \{Question\}\}]}
\end{tcolorbox}
\caption{Prompt for the Comparison Models.}
\label{tab:prompt_1}
\end{table}
%===================prompt 1

%===========================prompt 2
\begin{table}[h]
\vspace{-1em}
\centering
\begin{tcolorbox}[colback=gray!5!white, colframe=gray!50!black,
                  title=Prompt Template for Experience Extraction, fonttitle=\bfseries,
                  sharp corners, boxrule=0.5pt]
\small
\texttt{\{"role": "system",} \\
\texttt{"content": "You are a Spatio-Temporal Reasoning Strategist. Distill a **Universal Abstract Principle** by translating actions into strategic definitions and generalizing details into abstract concepts."\}} \\

\texttt{\{"role": "user",} \\
\texttt{"content": "--- STRATEGY DEFINITIONS ---} \\
\texttt{- [Action List with Strategic Descriptions...]} \\

\texttt{--- CRITICAL RULES ---} \\
\texttt{1. **NO ACTION NAMES**: Use bolded strategic descriptions only.} \\
\texttt{2. **STRICT GENERALIZATION**: Replace specific objects (e.g., car) with abstract terms (e.g., dynamic object).} \\

\texttt{--- TASK ---} \\
\texttt{Analyze: [Parent Context] | [Chosen Strategy] | [Rejected Strategy]} \\
\texttt{Output a single, dense heuristic sentence: 'To [Goal] in [Context], proceed by [Chosen Action] to [Outcome], avoiding [Rejected Action] which risks [Error].'"\}}
\end{tcolorbox}
\caption{Prompt for Experience Extraction.}
\label{tab:prompt_2}
\end{table}
%===========================prompt 2
\subsection{Implementation Details} \hypertarget{app:id}{}\label{app:id}
We provide experimental details in the main experiment here.
For all main experimental results, we uniformly sampled the videos, limiting the maximum number of frames to 30. 
The system prompt used for the baseline model are shown in \tabref{tab:prompt_1}.
During the inference phase, the max length of tokens is set to 8192 and the Temperature is set to 0.9. 
In reasoning exploration stage, we configure the MCTS to run for a total of 30 iterations per sample. 
For each expansion step, the VLM generates $|\mathcal{C}|=n=8$ candidate sibling nodes. 
To evaluate these candidates, we perform 4 simulations for each node. 
Following the pruning process, we retain the top 4 nodes ($|D|=m=4$) for subsequent tree growth.
To construct the contrastive dataset $\mathcal{P}$, we set the threshold $\lambda$ to 0.75 and $\alpha$ to 0.30.
In path-aware experience extraction stage, we set the temperature to 0.7 and $top\_p$ to 0.9 to encourage the generation of diverse insights.
The specific prompts for experience extraction and improvement are presented in \tabref{tab:prompt_2} and \tabref{tab:prompt_3}.
During the path-aware experience utilization stage, we employ the all-MiniLM-L6-v2 \cite{yin2024study} sentence transformer to encode the video-query contexts for semantic similarity search.
Regarding the experimental setup, all experimental results are the average results of 5 different random seeds, and the experiments are conducted on three NVIDIA A100 GPUs.

%===========================prompt 3
\begin{table}[h]
\centering
\begin{tcolorbox}[colback=gray!5!white, colframe=gray!50!black,
                  title=Prompt Template for Experience Refinement, fonttitle=\bfseries,
                  sharp corners, boxrule=0.5pt]
\small
\texttt{\{"role": "system",} \\
\texttt{"content": "You are a Spatio-Temporal Knowledge Base Administrator. Integrate a NEW INSIGHT into the KB while maintaining conciseness and distinctness."\}} \\

\texttt{\{"role": "user",} \\
\texttt{"content": "--- CURRENT KB ---} \\
\texttt{[Index]: [Principle]...} \\

\texttt{--- NEW INSIGHT ---} \\
\texttt{\{new\_insight\}} \\

\texttt{--- DECISION RULES ---} \\
\texttt{1. **merge**: Rewrite existing principle if insight is similar.} \\
\texttt{2. **add**: Propose as a new principle if novel.} \\
\texttt{3. **ignore**: Return empty array if redundant.} \\

\texttt{--- STRICT JSON OUTPUT FORMAT ---} \\
\texttt{- ADD: [\{"option": "add", "experience": "..."\}]} \\
\texttt{- MERGE: [\{"option": "merge", "experience": "...", "merged\_from": ["idx"]\}]} \\
\texttt{- IGNORE: []"\}}
\end{tcolorbox}
\caption{Prompt for Experience Refinement.}
\label{tab:prompt_3}
\end{table}
%===========================prompt 3

\section{Additional Results} \hypertarget{app:ar}{}\label{app:ar}
In this section, we supplement additional experimental results and method analyses, covering six core dimensions:cross-domain generalization \secref{app:cdg}, inference time scaling \secref{app:its},  comparison with other search methods \secref{app:sm}, computational cost \secref{app:cost}, saliency analysis, and case studies \secref{app:cs}, so as to further verify the effectiveness and superiority of our method.

\subsection{Analysis on Cross-Domain Generalization} 
\hypertarget{app:cdg}{}\label{app:cdg}
In this section, we explore whether the experiences obtained by \sysname{} can achieve cross-dataset generalization. 
Specifically, we take VLM4D \cite{zhou2025vlm4d}, DSI \cite{zhang2025dsi}, and VSI \cite{yang2025thinking} as target datasets respectively, and use the experiences from the other two datasets to guide the reasoning of VLMs. 
The experimental results are shown in \tabref{tab:cdg}.
The experimental results demonstrate that the experiences obtained by \sysname{} can achieve cross-domain generalization. 
Under all experimental settings, the model achieves better performance than the Vanilla model after being guided by experiences. 
%For instance, when VLM4D is used as the target domain, \sysname{} improves the performance of Qwen3.5-9B by 2.10\%. 
This result reveals that the experiences obtained by the \sysname{} method have universal ability to guide the model in enhancing its spatialtemporal reasoning capability.
\vspace{-1em}
\begin{table}[h]
\centering
\begin{tabular}{llcccc}
\toprule
Model Type & Methods & D+V$\rightarrow$M & V+M$\rightarrow$D & D+M$\rightarrow$V & Average \\
\midrule
\multirow{2}{*}{Qwen3.5-9b\cite{team2026qwen3}} & Vanilla & 65.91 & 44.30 & 54.87 & 55.03 \\
 & \sysname{} & 68.21 & 48.66 & 60.48 & 59.11 \\
\midrule
\multirow{2}{*}{Qwen3-vl-8b\cite{bai2025qwen3}} & Vanilla & 58.98 & 41.47 & 42.15 & 47.53 \\
 & \sysname{} & 60.72 & 42.11 & 49.34 & 50.72 \\
\midrule
\multirow{2}{*}{InternVL3.5-8B\cite{wang2025internvl3}} & Vanilla & 42.23 & 36.42 & 35.05 & 37.90 \\
 & \sysname{} & 44.09 & 40.30 & 38.21 & 40.87 \\
\midrule
\multirow{2}{*}{LLaVA-NeXT-7B\cite{li2024llava}} & Vanilla & 36.22 & 33.32 & 30.08 & 33.21 \\
 & \sysname{} & 41.69 & 36.22 & 33.37 & 37.09 \\
\bottomrule
\end{tabular}
\vspace{1em}
\caption{Analysis on Cross-Domain Generalization \protect\footnotemark.}
\label{tab:cdg}
\end{table}

\footnotetext{For the sake of simplicity, we denote datasets VLM4D \cite{zhou2025vlm4d}, DSI \cite{zhang2025dsi}, and VSI \cite{yang2025thinking} by the letters M, D, and V, respectively.}

\subsection{Analysis on Inference Time Scaling} 
\begin{figure*}[hb]
    \centering
    \resizebox{1\textwidth}{!}{%
        \includegraphics{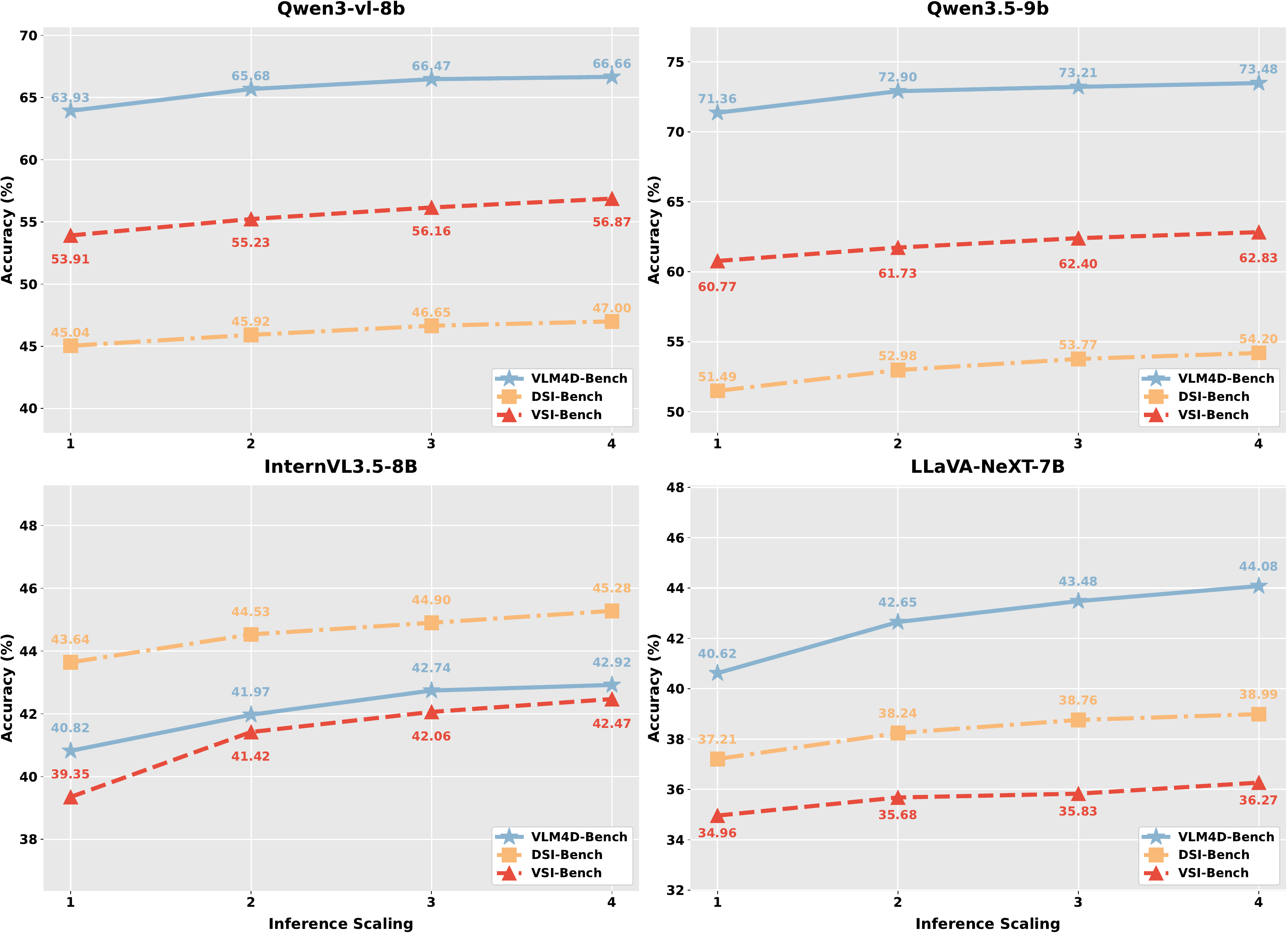} 
    }
    \caption{Analysis on Inference Time Scaling.}
    \label{fig:its} 
\end{figure*}

\hypertarget{app:its}{}\label{app:its}
In this section, we explore the impact of inference time scaling on the performance of our method. 
Specifically, during the inference process, we gradually increase the number of sample-specific sub-bank $\mathcal{E}_{(V^*, Q^*, Y^*)}$ obtained in the adaptive experience retrieval stage. 
As shown in \figref{fig:its}, under all settings, introducing more experiences as reasoning guidelines leads to a continuous improvement in method performance.

\begin{wraptable}[13]{r}{0.6\textwidth}
\vspace{-0.7em}
\begin{tabular}{lcccc}
\toprule
Model & VLM4D & DSI & VSI & Average \\
\midrule
Vanilla\cite{team2026qwen3} & 65.91 & 44.30 & 54.87 & 55.03 \\
Mulberry\cite{yao2024mulberry} & 67.96 & 45.14 & 55.67 & 56.26 \\
LlamaV-o1\cite{thawakar2025llamav} & 66.87 & 44.71 & 55.52 & 55.70 \\
LLaVA-CoT\cite{xu2025llava} & 65.11 & 45.70 & 56.86 & 55.89 \\
AR-MCTS\cite{dong2025progressive} & 67.64 & 50.40 & 59.41 & 59.15 \\
Astar\cite{wu2026astar} & 68.88 & 48.72 & 58.85 & 58.82 \\
\sysname{} & \textbf{71.36} & \textbf{51.49} & \textbf{60.77} & \textbf{61.17} \\
\bottomrule
\end{tabular}
%\vspace{1em}
\caption{Performance comparison with other search based methods using Qwen3.5-9b as backbone.}
\label{tab:sm}
\end{wraptable}

\subsection{Comparison with Other Search Based Methods} 
\hypertarget{app:sm}{}\label{app:sm}
In this section, we present a comparative analy-
sis of UCoT and existing search based or experiential multimodal reasoning meth-
ods.
Specifically, the baseline methods we compared include: Mulberry\cite{yao2024mulberry}, LlamaV-o1\cite{thawakar2025llamav}, LLaVA-CoT\cite{xu2025llava}, AR-MCTS\cite{dong2025progressive} and Astar\cite{wu2026astar}.
The results are presented in \tabref{tab:sm}. 
Experimental results demonstrate that, in most settings, our \sysname{} method is able to more effectively integrate the inherent reasoning capabilities of VLMs with external experience, thereby achieving exceptional spatiotemporal reasoning performance.
For example, on the challenging VLM4D dataset, \sysname{} outperforms Astar, the outcome-based experiential method that achieves the second-best performance, by 2.48\%.
This result highlights the contribution of using visual information as a reward: only when failure details are finely perceived can they provide useful guidance for future decision-making.

\begin{wraptable}[11]{r}{0.6\textwidth}
\vspace{-0.7em}
\begin{tabular}{lcc}
\toprule
Model & Prep. Time (h) & Avg Acc. (\%) \\
\midrule
VLM-3R\cite{fan2025vlm} & 34.3 & 44.14 \\
Spatial-MLLM\cite{wu2025spatial} & 27.3 & 42.60 \\
AR-MCTS\cite{dong2025progressive} & 16.4 & 59.15 \\
Astar\cite{wu2026astar} & 3.2 & 58.82 \\
\sysname{} & \textbf{3.2} & \textbf{61.17} \\
\bottomrule
\end{tabular}
\caption{Efficiency comparison with baseline methods using Qwen3.5-9B as backbone.}
\label{tab:cost}
\end{wraptable}

\subsection{Analysis on Computational Cost}
\hypertarget{app:cost}{}\label{app:cost}
Standard MCTS-style reasoning search often brings substantial computational overhead, while training-based spatio-temporal multimodal methods demand heavy time investment for parameter tuning.
In this section, we analyze the computation-accuracy trade-off of \sysname{} by quantifying its preparation cost under identical hardware settings.
Specifically, we adopt preparation time as the core efficiency metric: for training-based baselines, this corresponds to full-model training time, whereas for search-based methods, it denotes the time cost for trajectory exploration over the benchmark samples.
We pair this metric with the average prediction accuracy across three spatio-temporal benchmarks to jointly compare overall performance.
As shown in \tabref{tab:cost}, \sysname{} achieves a favorable balance between computation cost and final accuracy, reaching an average accuracy of $61.17\%$ with only $3.2$ hours of preparation time.
It matches the fast search baseline Astar in wall-clock time ($3.2$ h) while obtaining a clear accuracy gain, and surpasses AR-MCTS by $2.02\%$ in accuracy despite drastically shorter preparation time.
Compared with training-based approaches including VLM-3R and Spatial-MLLM, \sysname{} cuts the preparation time from $27.3$–$34.3$ hours down to $3.2$ hours and delivers much stronger prediction performance.
These observations demonstrate that our experience-library-based MCTS design introduces only a one-time upfront overhead; after library construction, inference remains lightweight, training-free, and well suited for scalable spatio-temporal reasoning.

\subsection{Analysis on Statistical Saliency} 
\hypertarget{app:sa}{}\label{app:sa}
To rigorously verify that the performance gains observed in our experiments are statistically significant and not due to random variation, we perform the Wilcoxon Signed-Rank Test \cite{kotz2012breakthroughs}. 
As a non-parametric statistical hypothesis test, it is particularly suitable for comparing paired performance metrics (i.e., VLM performance with vs. without \sysname{}) across various benchmarks without assuming a normal distribution of the data.

\fakeparagraph{Hypothesis Setting.} 
We test the null hypothesis ($H_0$) that there is no significant difference in reasoning accuracy between the baseline VLMs and those empowered by the \sysname{} framework. 
The alternative hypothesis ($H_1$) posits that the incorporation of our process-aware experience paradigm leads to a statistically significant improvement in spatiotemporal reasoning.

\fakeparagraph{Results Analysis and Conclusion.} 
We adopt a standard significance level of $\alpha = 0.05$. As summarized in Table \ref{tab:sa}, we report the calculated p-values for four backbone models (Qwen3-VL-8B, Qwen3.5-9B, InternVL3.5-8B, and LLaVA-NeXT-7B) across three primary benchmarks.
The empirical results show that all calculated p-values are significantly below the $0.05$ threshold. Notably, on the VLM4D-Bench, p-values for all models remain in the order of $10^{-3}$ to $10^{-4}$, indicating a highly robust performance leap. Since all p-values across all tested dimensions are consistently less than $\alpha$, we reject the null hypothesis. These findings provide strong statistical evidence that \sysname{} consistently and significantly enhances the spatiotemporal reasoning capabilities of diverse VLMs.

\begin{table}[ht]
\centering
\begin{tabular}{lccc}
\toprule
\textbf{Model} & \textbf{VLM4D-Bench} & \textbf{DSI-Bench} & \textbf{VSI-Bench} \\
\midrule
Qwen3-VL-8B \cite{bai2025qwen3}    & $2.86 \times 10^{-4}$ & $2.17 \times 10^{-3}$ & $5.40 \times 10^{-3}$ \\
Qwen3.5-9B \cite{team2026qwen3}     & $4.88 \times 10^{-4}$ & $5.01 \times 10^{-3}$ & $8.77 \times 10^{-3}$ \\
InternVL3.5-8B \cite{wang2025internvl3} & $4.63 \times 10^{-4}$ & $3.11 \times 10^{-2}$ & $3.62 \times 10^{-4}$ \\
LLaVA-NeXT-7B \cite{li2024llava}  & $1.58 \times 10^{-3}$ & $7.29 \times 10^{-3}$ & $3.45 \times 10^{-4}$ \\
\bottomrule
\end{tabular}
\vspace{1em}
\caption{Statistical significance results ($\alpha = 0.05$).}
\label{tab:sa}
\end{table}

\vspace{-1em}
\subsection{Case Study} 
\begin{figure*}[!h]
    \centering
    \resizebox{\textwidth}{!}{%
        \includegraphics{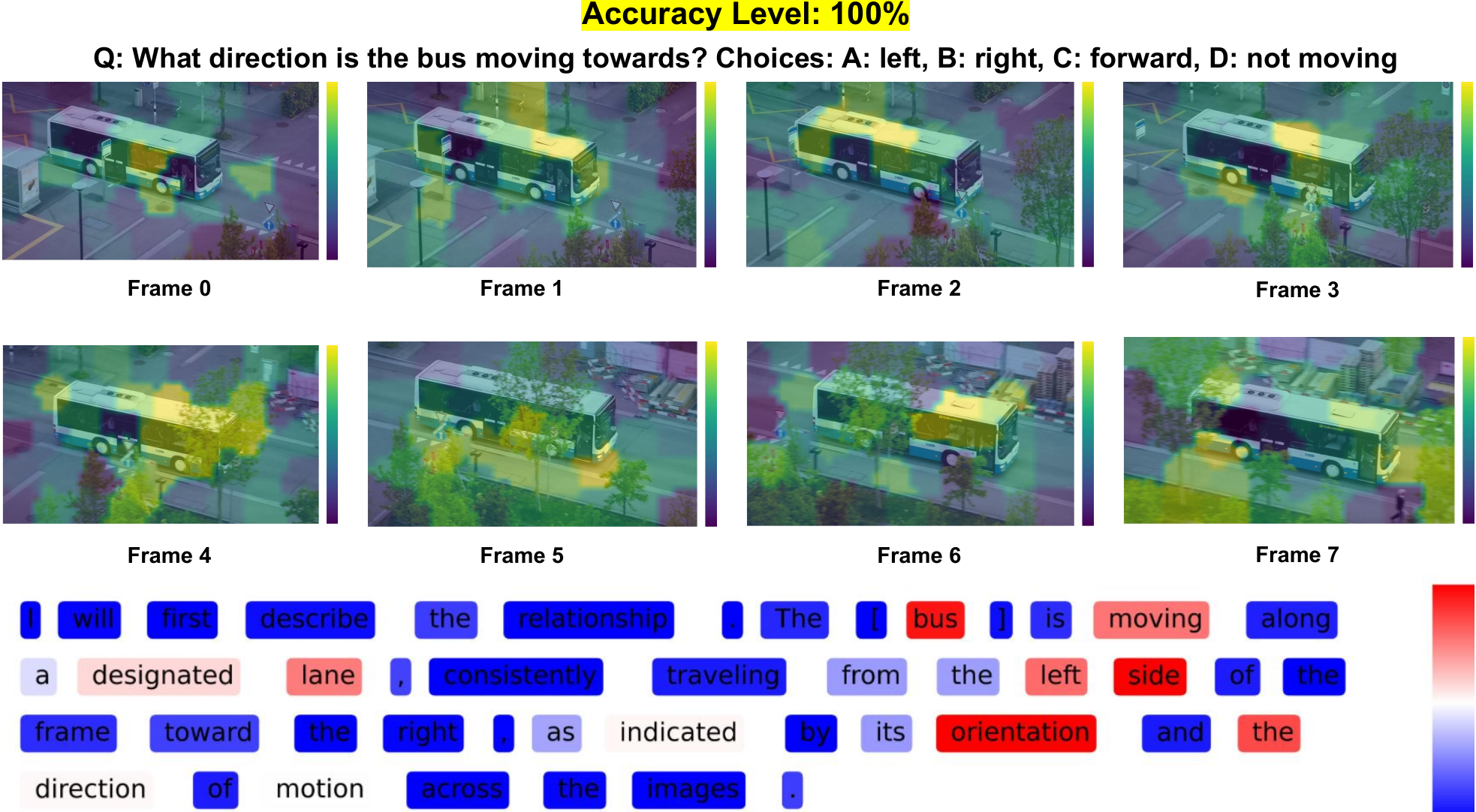} 
    }
    \vspace{0.3em}
    \caption{A case study on VLM4D dataset using Qwen3.5-9B.}
    \label{fig:case_1} 
\end{figure*}

\begin{figure*}[!h]
    \centering
    \resizebox{\textwidth}{!}{%
        \includegraphics{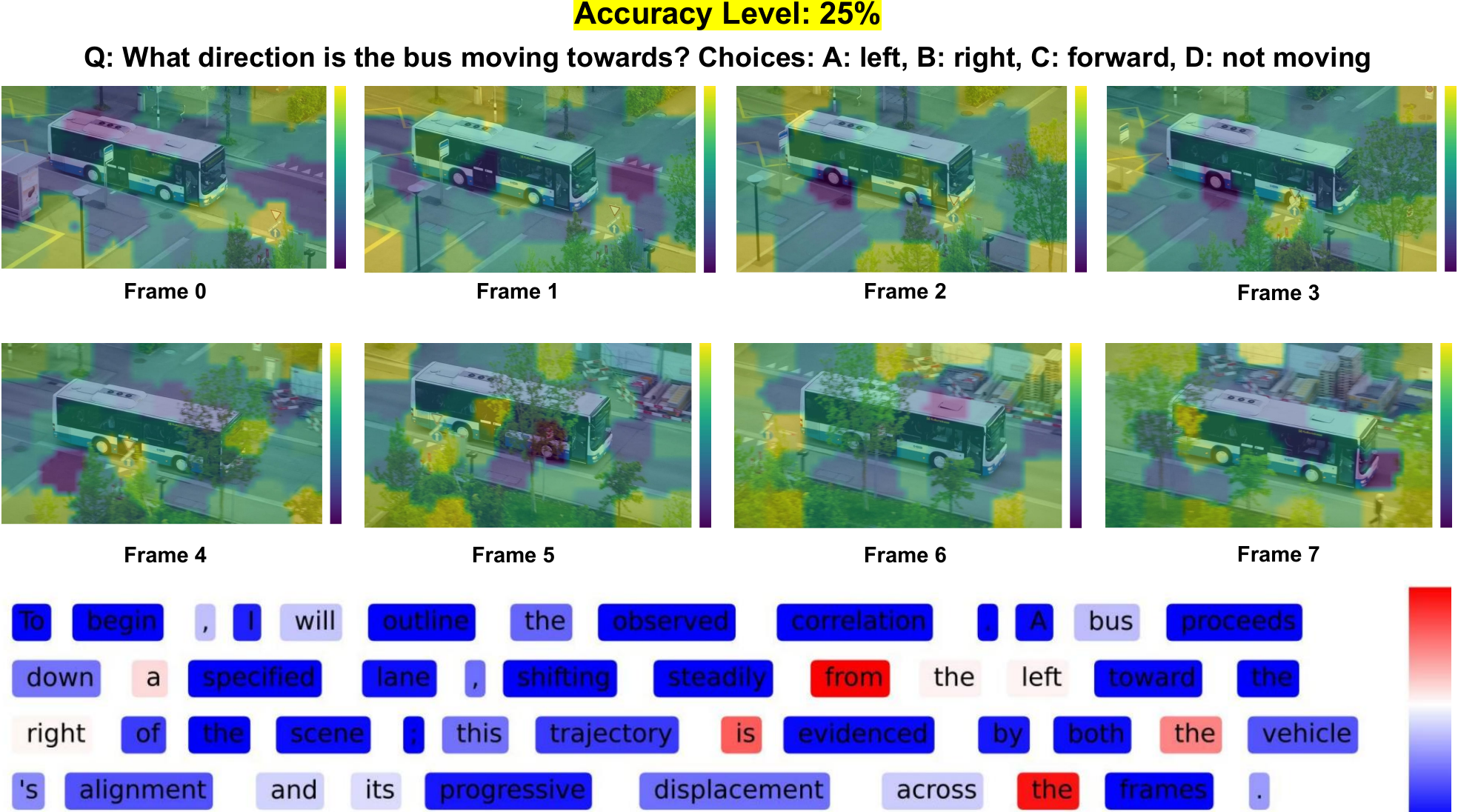} 
    }
    \vspace{1em}
    \caption{A case study on VLM4D dataset using Qwen3.5-9B.}
    \label{fig:case_2} 
\end{figure*}

\begin{figure*}[!h]
    \centering
    \resizebox{\textwidth}{!}{%
        \includegraphics{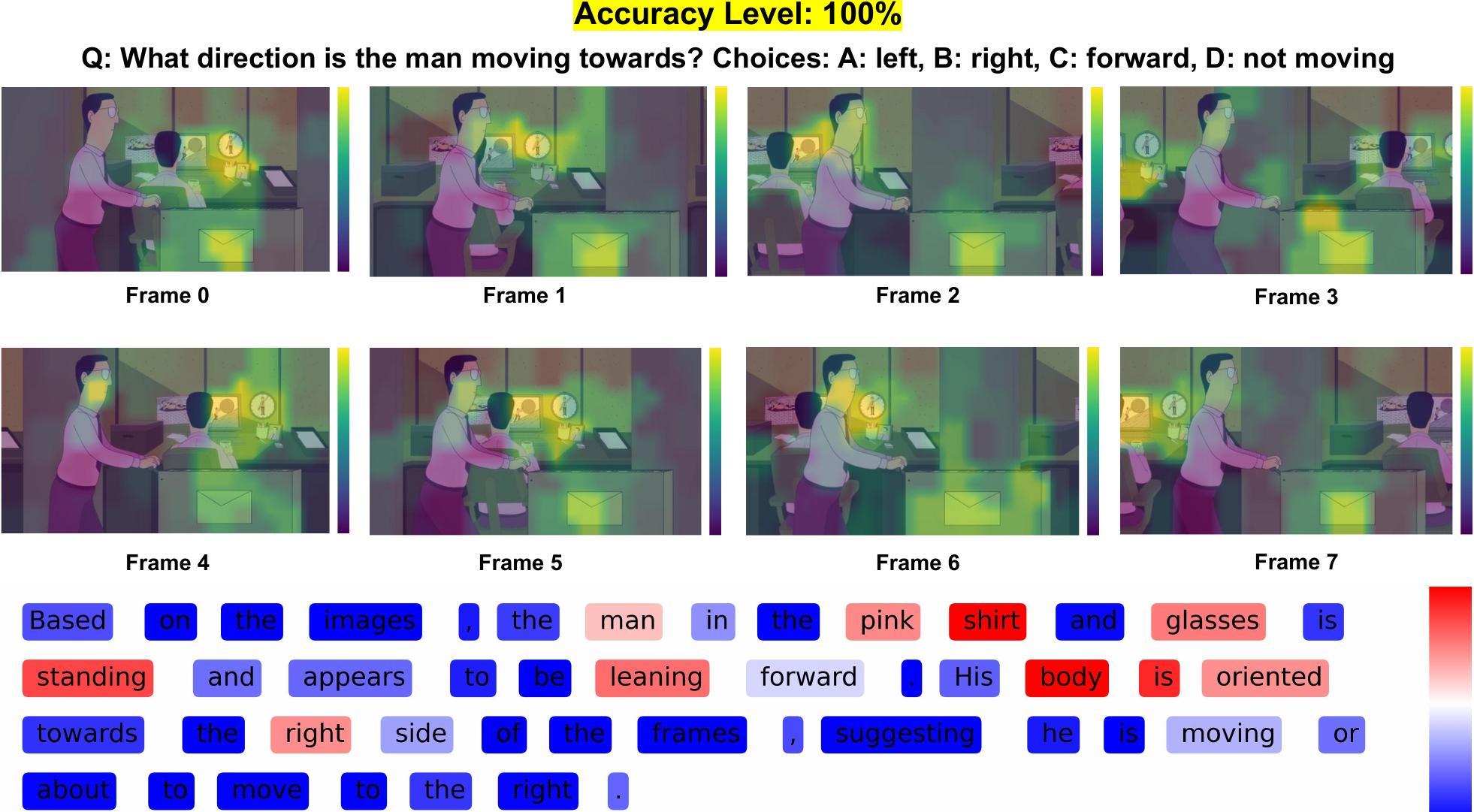} 
    }
    \vspace{0.3em}
    \caption{A case study on DSI dataset using Qwen3.5-9B.}
    \label{fig:case_3} 
\end{figure*}

\begin{figure*}[!h]
    \centering
    \resizebox{\textwidth}{!}{%
        \includegraphics{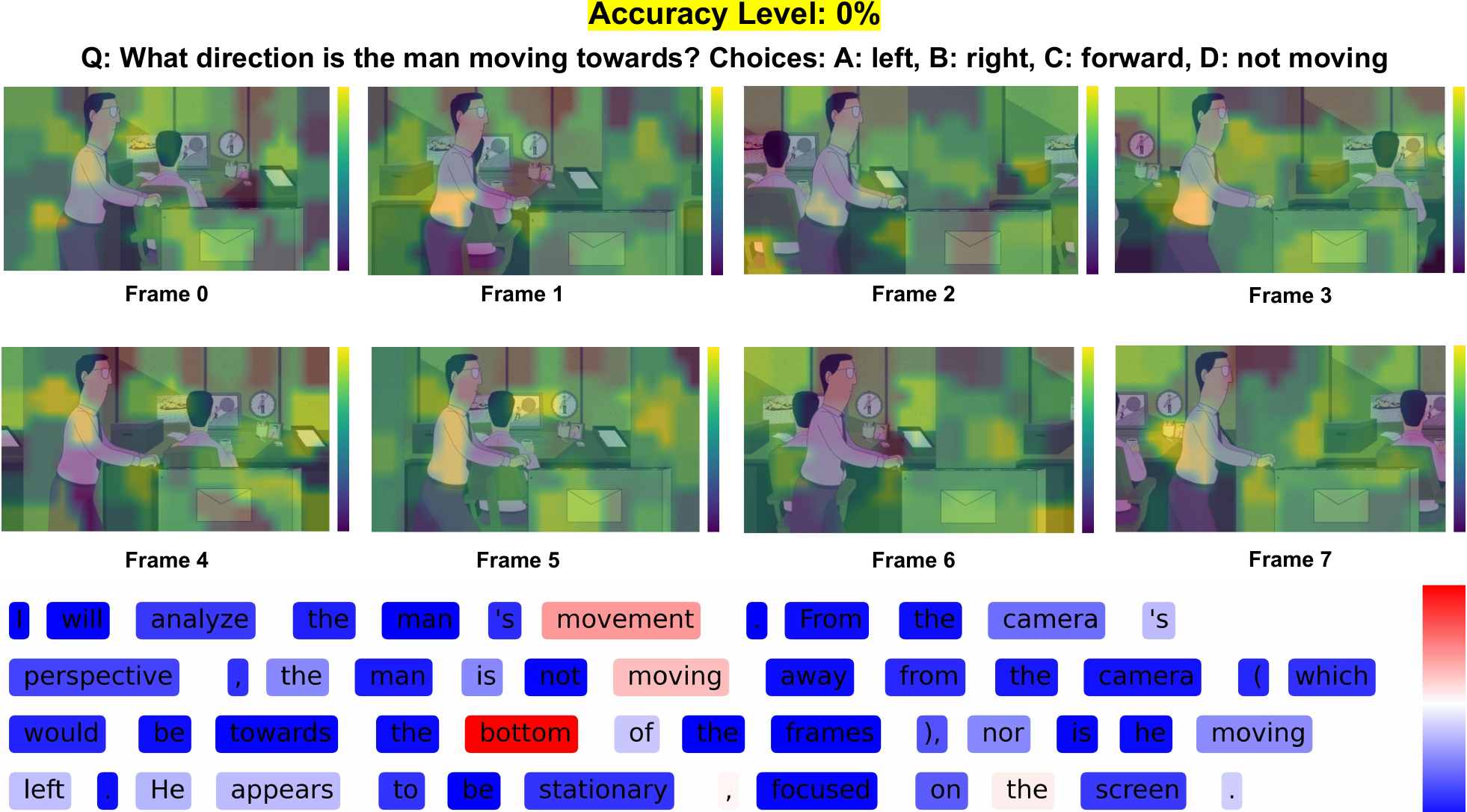} 
    }
    \vspace{1em}
    \caption{A case study on DSI dataset using Qwen3.5-9B.}
    \label{fig:case_4} 
\end{figure*}

\begin{figure*}[!h]
    \centering
    \resizebox{\textwidth}{!}{%
        \includegraphics{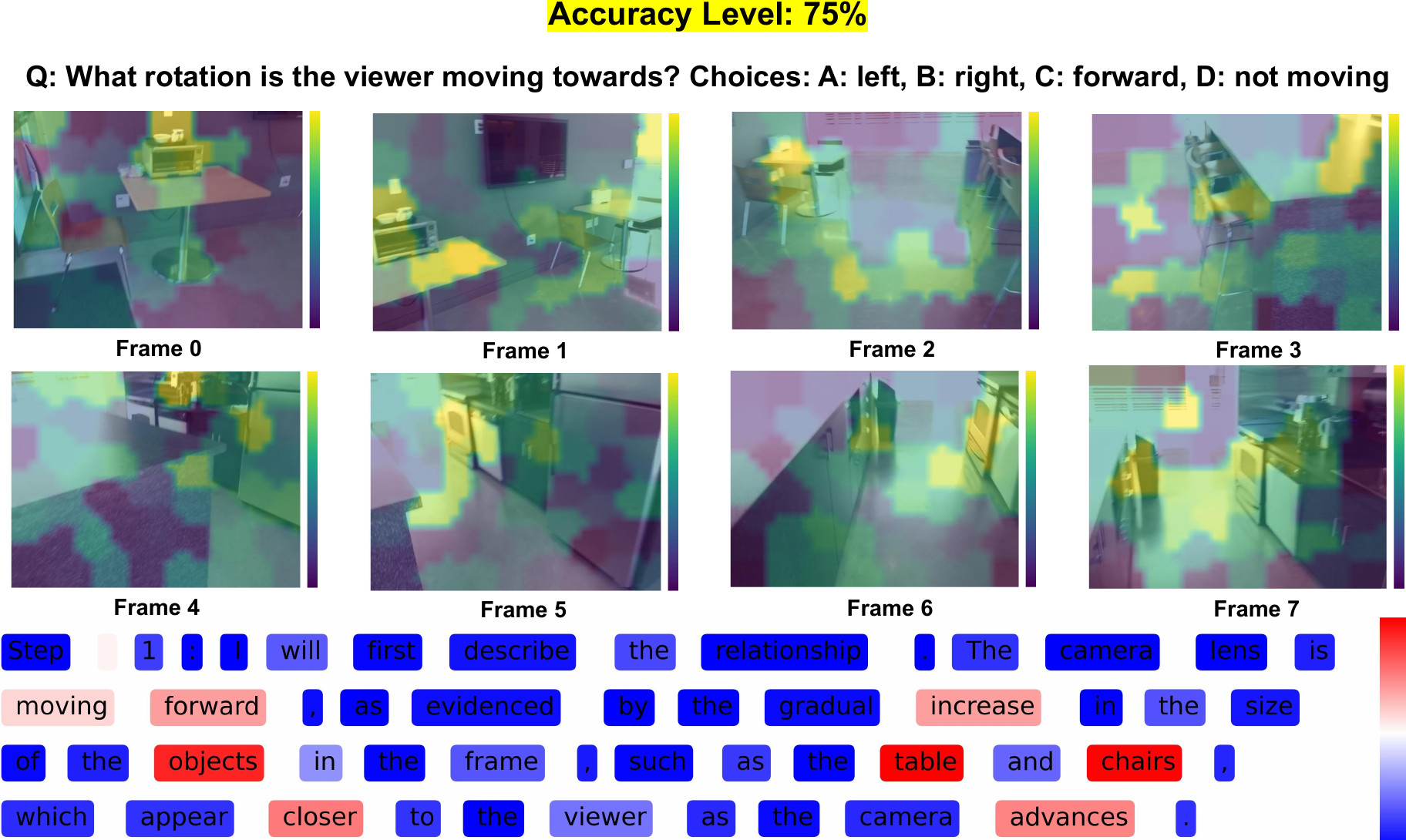} 
    }
    \vspace{0.3em}
    \caption{A case study on VSI dataset using Qwen3.5-9B.}
    \label{fig:case_5} 
\end{figure*}

\begin{figure*}[!h]
    \centering
    \resizebox{\textwidth}{!}{%
        \includegraphics{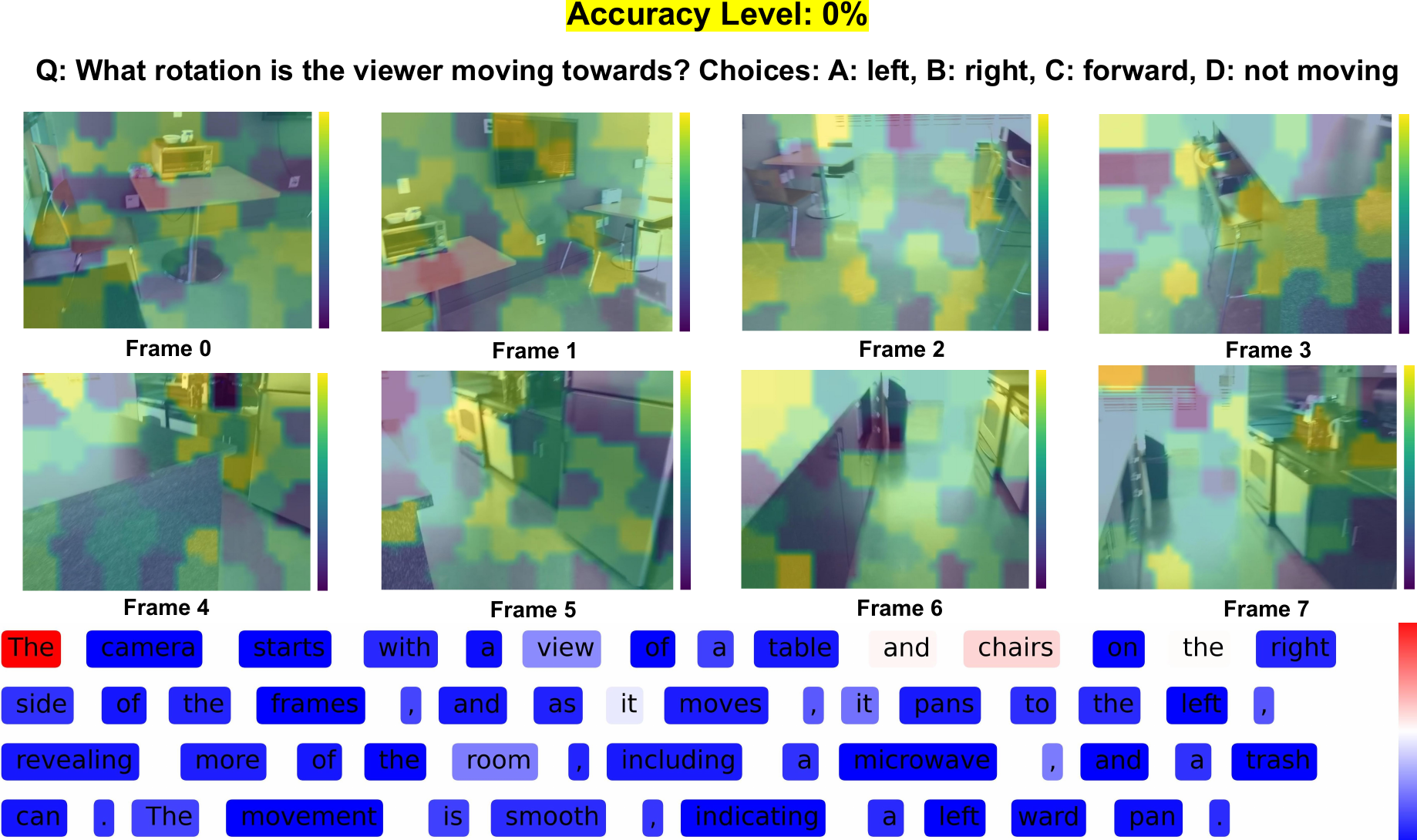} 
    }
    \vspace{1em}
    \caption{A case study on VSI dataset using Qwen3.5-9B.}
    \label{fig:case_6} 
\end{figure*}

\hypertarget{app:cs}{}\label{app:cs}
We conduct a case study with Qwen3.5-9B on the VLM4D, DSI, and VSI datasets to inspect model reasoning behavior.
We visualize region attribution $C_{i}^{j}$ and token-wise VD metric for reasoning paths of varying quality, as shown in \figref{fig:case_1}--\figref{fig:case_6}.

\begin{algorithm}[t]
\caption{Path-aware Reasoning Exploration}
\renewcommand{\baselinestretch}{1.1}\selectfont
\label{algorithm:stage_1}
\begin{algorithmic}[1]
\State \textbf{Input:} Seed dataset $\mathbb{D}$, VLM $\text{VLM}(\cdot)$, Action set $\mathcal{A} = \{a_1, \dots, a_7\}$, Exploration budget $T$, Expansion size $n$, Pruning size $m$, Contrastive threshold $\alpha$.
\State \textbf{Output:} High-quality reasoning path set $\mathcal{P}$.
\State Initialize action space$ A = \{a_1, a_2, a_3, a_4, a_5, a_6, a_7\}$
\State Initialize repository $\mathcal{P}\gets \emptyset$
\For{each sample $(V, Q, Y) \in \mathbb{D}$}
    \State Initialize tree $\mathcal{T}$ with root $S_0 = (V, Q)$;
    \For{$iter = 1$ \textbf{to} $T$}
        \State \textit{// (1) Selection}
        \State $S_{curr} \gets S_0$;
        \While{$S_{curr}$ is not a leaf node}
            \State $r^* \gets \arg\max_{r \in \text{children}(S_{curr})} UCT(r)$;
            \State $S_{curr} \gets S_{curr} \cup \{r^*\}$;
        \EndWhile
        
        \State \textit{// (2) Expansion}
        \State $\mathcal{C} \gets \emptyset$;
        \State $a \gets \text{Sample from } \mathcal{A}$;
        \For{$i = 1$ \textbf{to} $n$}
            
            \State $r_{t,i} \sim \text{VLM}(S_{curr}, a)$ \Comment{Generate candidate step};
            \State $\mathcal{C} \gets \mathcal{C} \cup \{r_{t,i}\}$;
        \EndFor
        
        \State \textit{// (3) Simulation}
        \For{each candidate $r_{t,j} \in \mathcal{C}$}
            \State Execute simulation rollouts to obtain path-aware reward $R(r_{t,j})$ \Comment{ \secref{sec:reward_pruning}};
        \EndFor
        
        \State \textit{// (4) Greedy Pruning (Submodular Maximization)}
        \State $D \gets \emptyset$;
        \While{$|D| < m$}
            \State $r^* \gets \arg\max_{r \in \mathcal{C} \setminus D} \left( F(D \cup \{r\}) - F(D) \right)$ \Comment{Marginal gain};
            \State $D \gets D \cup \{r^*\}$;
        \EndWhile
        \State Append $D$ to $\mathcal{T}$ as children of $S_{curr}$; \State Prune $\mathcal{C} \setminus D$;
        
        \State \textit{// (5) Backpropagation}
        \State Update $Q(r)$ and $N(r)$ for all nodes in the path from $D$ to $S_0$;
    \EndFor
    \State \textit{// (6) Contrastive Pair Harvesting}
    \For{each internal node $S \in \mathcal{T}$}
        \State $\mathcal{K} \gets \text{children}(S)$;
        \For{each pair $(r_i, r_j) \in \mathcal{K} \times \mathcal{K}$}
            \If{$Q(r_i) - Q(r_j) > \lambda$}
                \State $\mathcal{P} \gets \mathcal{P} \cup \{ (r_i, r_j) \}$ \Comment{Collect sibling pairs};
            \EndIf
        \EndFor
    \EndFor
\EndFor
\State \textbf{Return} $\mathcal{P}$
\end{algorithmic}
\end{algorithm}

%%%%%%%%%%%%%%%%%%%%%%%%%%%%%%%%%%%%%%%%%%%%%%%%%%%%%%%%%%%%

\end{document}